\documentclass[10pt,twocolumn,letterpaper]{article}

\usepackage[pagenumbers]{cvpr}     

\definecolor{cvprblue}{rgb}{0.21,0.49,0.74}
\usepackage[pagebackref,breaklinks,colorlinks,allcolors=cvprblue]{hyperref}

\usepackage{booktabs}
\usepackage{multirow}
\usepackage{graphicx}
\usepackage{bm}
\usepackage{tikz}
\usepackage{rotating}
\usepackage[table]{xcolor}

\definecolor{bestcolor}{rgb}{0.21,0.49,0.74} 

\def\confName{CVPR}
\def\confYear{2027}

\title{4D-FAR: Fast and Robust 4D Non-rigid Point Cloud Registration from Sparse Correspondences}

\author{Lorenzo Pettinari \quad Sidaty El Hadramy \quad Leo Widmer\\
Paul Friedrich \quad Michael Wehrli \quad Philippe C. Cattin\\
Department of Biomedical Engineering, University of Basel\\
Allschwil, Switzerland\\
{\tt\small lorenzo.pettinari@unibas.ch}
}

\begin{document}

\twocolumn[{%
  \renewcommand\twocolumn[1][]{#1}%
  \maketitle
  \begin{center}
    \captionsetup{type=figure}
    \newlength\colw \setlength\colw{\dimexpr(\textwidth-\columnsep)/2\relax}%
    \makebox[\colw][c]{\includegraphics[width=0.5\textwidth]{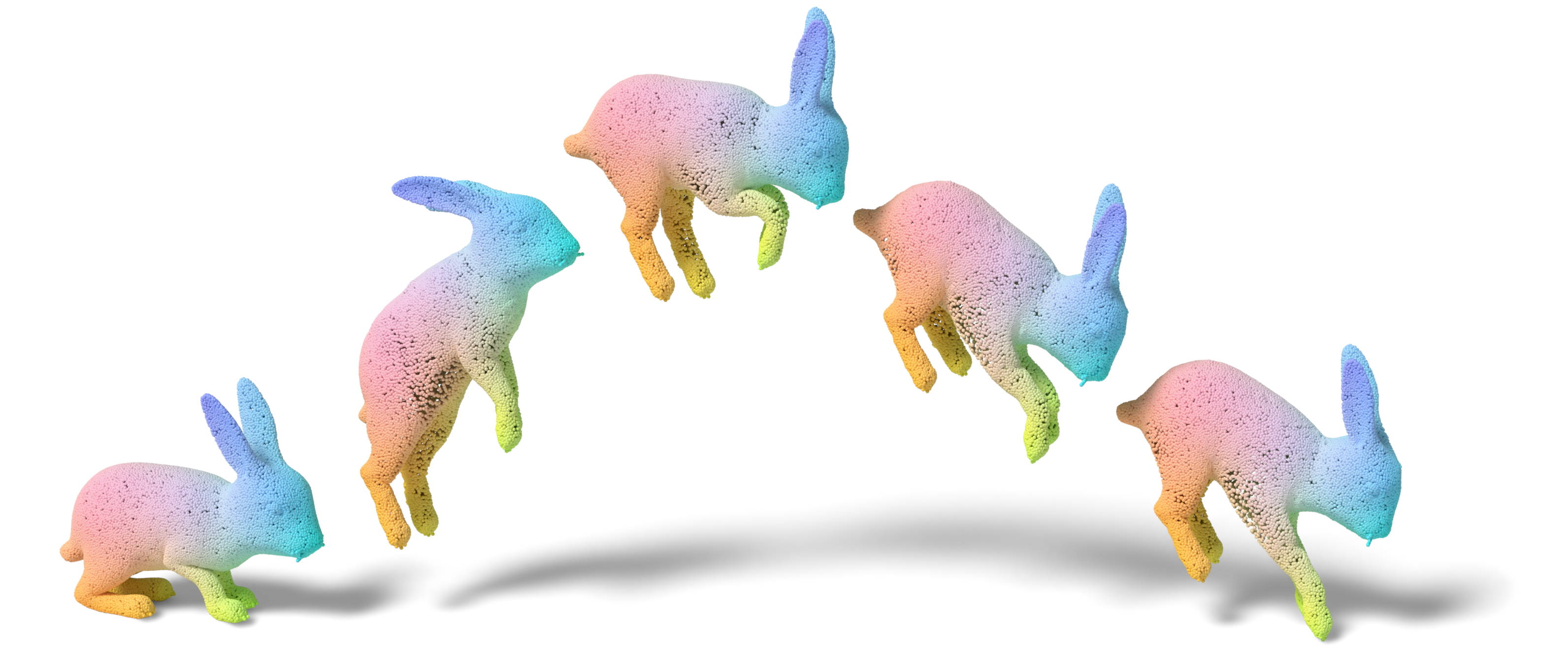}}%
    \hspace{\columnsep}%
    \makebox[\colw][c]{\includegraphics[width=0.375\textwidth]{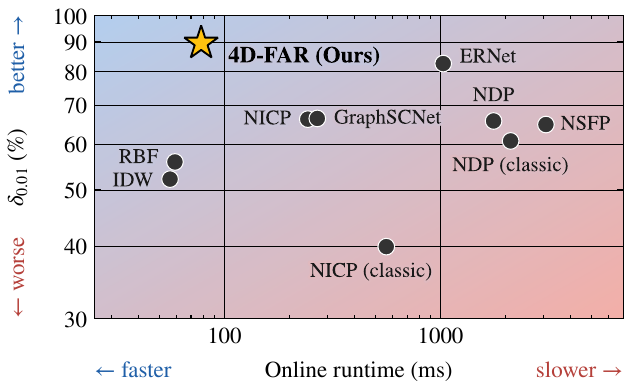}}
    \caption{\textbf{4D-FAR} reconstructs dense 4D deformations from sparse correspondences in a single feed-forward pass (left). Bridging the gap between fast interpolators and slow optimization, 4D-FAR achieves the best of both worlds, as shown on DeformingThings4D-Animals (right): state-of-the-art accuracy and \textbf{13$\times$ faster} online inference than the closest competitor (including Lepard~\cite{li2022lepard} matching time).}
    \label{fig:figure_demo}
  \end{center}
  \vspace{1em}
}]
\begin{abstract}
Dynamic scene understanding and human motion capture relies on 4D non-rigid point cloud registration, which must satisfy four central requirements: high accuracy under large motion, robustness to sensor noise and occlusions, real-time computational efficiency, and ${SE}(3)$-equivariance under arbitrary sensor viewpoints. Existing methods struggle to simultaneously meet these demands, either relying on slow test-time optimization or failing to reliably propagate sparse, noisy correspondences across dynamic surfaces. We introduce 4D-FAR, a feed-forward framework that satisfies all four criteria by reconstructing dense, temporally coherent deformation fields from sparse correspondences. 4D-FAR decomposes the source geometry into Heat Kernel Signature (HKS)-guided soft partitions that allocate more capacity to geometrically complex regions. Within each partition, sparse correspondences are aggregated into local deformation tokens, which are refined across space and time using factorized attention. These tokens are then decoded and smoothly blended across the surface to recover continuous 3D displacements.  
4D-FAR outperforms state-of-the-art methods in both accuracy and speed on DeformingThings4D, achieving a superior accuracy-efficiency trade-off with strong zero-shot generalization on CAPE and robustness to noise and occlusion.
Code and visualizations are available at: \href{https://lorenzopettinari.github.io/4DFAR/}{https://lorenzopettinari.github.io/4DFAR/}
\end{abstract}

\section{Introduction}
\label{sec:intro}

With the increased availability of 3D sensing technologies~\cite{Anagnostopoulos2024-qe}, 4D non-rigid point cloud registration has become an important task in dynamic scene understanding~\cite{deng2022survey,monji2023review}. It aims to establish correspondences between point clouds captured at different timestamps while accounting for the non-rigid deformations of objects over time~\cite{yuan2023non}. Due to its relevance in applications such as robotic manipulation~\cite{Tang2016-ge}, human motion capturing~\cite{Bogo2017-vc}, autonomous navigation~\cite{li20214dcomplete}, and augmented reality~\cite{Haouchine2013-zt}, multiple methods for 4D point cloud registration have been proposed \cite{he2025ernet, li2021neural}. Beyond \textbf{accurate deformation estimation}, practical methods must satisfy several key requirements, including \textbf{robustness to sensor noise and partial observations} caused by occlusions, \textbf{computational efficiency} to enable real-time applications, and \textbf{$\bm{SE(3)}$-equivariance}, ensuring consistent registration results under arbitrary rotations and translations. These properties are particularly important in real-world scenarios, where sensor viewpoints and object orientations can vary significantly, and timely motion estimation is essential for downstream tasks~\cite{Anagnostopoulos2024-qe}.

We propose \textbf{4D-FAR}, an $SE(3)$-equivariant feed-forward framework designed for fast and robust non-rigid point cloud registration from sparse correspondences. 
4D-FAR represents deformations over the fixed source geometry through a soft decomposition into overlapping local partitions, with Heat Kernel Signature (HKS)~\cite{sun2009concise} guiding finer spatial partitioning in geometrically complex regions. Within each partition, sparse correspondences are aggregated into latent tokens and refined using factorized space-time attention. Each refined token then parameterizes a local latent field, which is smoothly blended across space to produce the final dense displacement field. The main contributions of our work are summarized as follows:
\begin{itemize}
    \item We propose 4D-FAR, a source-anchored framework that reconstructs dense, temporally coherent deformations from sparse correspondences, while remaining robust to correspondence outliers and compatible with different off-the-shelf correspondence extractors.
    \item We evaluate 4D-FAR on two public benchmarks, DeformingThings4D~\cite{li20214dcomplete} and CAPE~\cite{ma2020learning}, achieving state-of-the-art registration accuracy on DeformingThings4D and demonstrating strong zero-shot generalization on CAPE while maintaining high computational efficiency.
    \item We demonstrate that 4D-FAR satisfies key requirements for practical 4D non-rigid registration by showing its robustness to multiple levels of noise unseen during training and to partial observations with up to 50\% occlusion, as well as its $SE(3)$-equivariance.
\end{itemize}

\section{Related Work}
\label{sec:related_work}

\paragraph{3D and 4D Non-Rigid Registration.}
Non-rigid point cloud registration has traditionally been addressed via \textit{optimization-based methods}. Classical approaches, such as Non-Rigid ICP (NICP)~\cite{amberg2007optimal} and Coherent Point Drift (CPD)~\cite{myronenko2010point}, iteratively estimate deformations by optimizing geometric alignment objectives with regularization. More recently, methods based on \textit{neural deformation fields}, such as Neural Scene Flow Prior (NSFP)~\cite{li2021neural} and Neural Deformation Pyramids (NDP)~\cite{li2022non}, parameterize continuous displacement functions via multilayer perceptrons. All these methods rely on test-time optimization (TTO), resulting in slow inference runtimes.
In contrast, \textit{feed-forward methods} avoid TTO by extracting correspondences from hand-crafted or learned features and directly predicting the deformation in a single pass. Extending registration to 4D sequences introduces additional challenges in maintaining temporal consistency. Two common strategies are to independently register each frame against a fixed source template or to chain consecutive frame-to-frame registrations. Independent registration degrades under large deformations and partial observations, whereas chained registration suffers from error accumulation and temporal drift~\cite{yuan2023non}. Following the first paradigm, ERNet~\cite{he2025ernet} addressed 4D non-rigid registration by estimating motion on an FPS-sampled deformation graph and iteratively refining node trajectories over time before propagating the deformation to the full point cloud. 
In contrast, 4D-FAR uses sparse correspondences extracted independently between the source and each target frame by an off-the-shelf matcher to predict a dense, temporally coherent 4D deformation field in a single feed-forward pass.

\paragraph{Sparse-to-Dense Deformation Estimation.}
Correspondence-based registration relies on sparse motion cues that can be obtained from different sources, including pairwise correspondence estimation and point tracking across sequences. Learning-based matching methods, such as Lepard~\cite{li2022lepard} and GeoTransformer~\cite{qin2023geotransformer}, establish correspondences between point cloud pairs. Alternatively, point-tracking methods, such as PIPs~\cite{harley2022particle}, TAPIR~\cite{doersch2023tapir}, and CoTracker~\cite{karaev2024cotracker}, provide point trajectories across video frames, which can serve as temporal correspondence cues. Regardless of their source, these correspondences are typically sparse and may contain outliers, making the propagation of their motion to unmatched points a central challenge. Classical \textit{interpolators}, including inverse-distance weighting~\cite{shepard1968two}, radial basis functions~\cite{de2007mesh}, and thin-plate splines~\cite{bookstein1989principal}, extend sparse displacements to a continuous domain in a feed-forward manner. However, these methods do not explicitly distinguish reliable from erroneous correspondences, potentially propagating matching errors to surrounding regions. To better constrain deformation estimation,~\textit{optimization-based approaches} incorporate correspondence constraints together with regularization~\cite{sorkine2007rigid}, using either continuous deformation models~\cite{li2022non} or graph-based representations~\cite{sumner2007embedded, amberg2007optimal}. Embedded Deformation~\cite{sumner2007embedded} represents dense motion through local transformations associated with graph nodes and blends them to deform the point cloud. Although these formulations provide a structured way to estimate deformation from sparse motion cues, they often require TTO for each input instance. A complementary strategy is to improve correspondence reliability by performing \textit{outlier rejection} before applying direct interpolation. Methods such as PointDSC~\cite{bai2021pointdsc} and GraphSCNet~\cite{qin2023deep} exploit spatial consistency to identify unreliable correspondences. 
However, spatial correspondence filtering alone ignores temporal cues that can help assess correspondence reliability across a sequence. 4D-FAR addresses this limitation by leveraging spatio-temporal information to propagate sparse correspondences into dense, temporally coherent deformation fields in a single feed-forward pass.

\paragraph{$\bm{SE(3)}$-Equivariance.}

Achieving $SE(3)$-equivariance is crucial in 3D learning to ensure that model predictions transform consistently under rigid transformations of the input point clouds. Existing registration approaches typically rely on $SE(3)$ data augmentation during training, which provides only approximate equivariance and wastes model capacity on learning pose variations from data \cite{he2025ernet,qin2023deep}. Another strategy is to use architectures that enforce equivariance by construction, such as tensor field networks~\cite{thomas2018tensor} and vector neuron networks~\cite{deng2021vector}. Alternatively, frame averaging~\cite{puny2021frame} achieves equivariance with standard neural architectures by canonicalizing inputs across a set of pose-equivariant coordinate frames and averaging the transformed predictions.
4D-FAR adopts Principal Component Analysis (PCA)-based frame averaging to achieve $SE(3)$-equivariant deformation predictions without constraining the underlying network architecture.

\section{Method}
\label{sec:method}

\begin{figure*}[htbp]
    \centering
    \includegraphics[width=\textwidth]{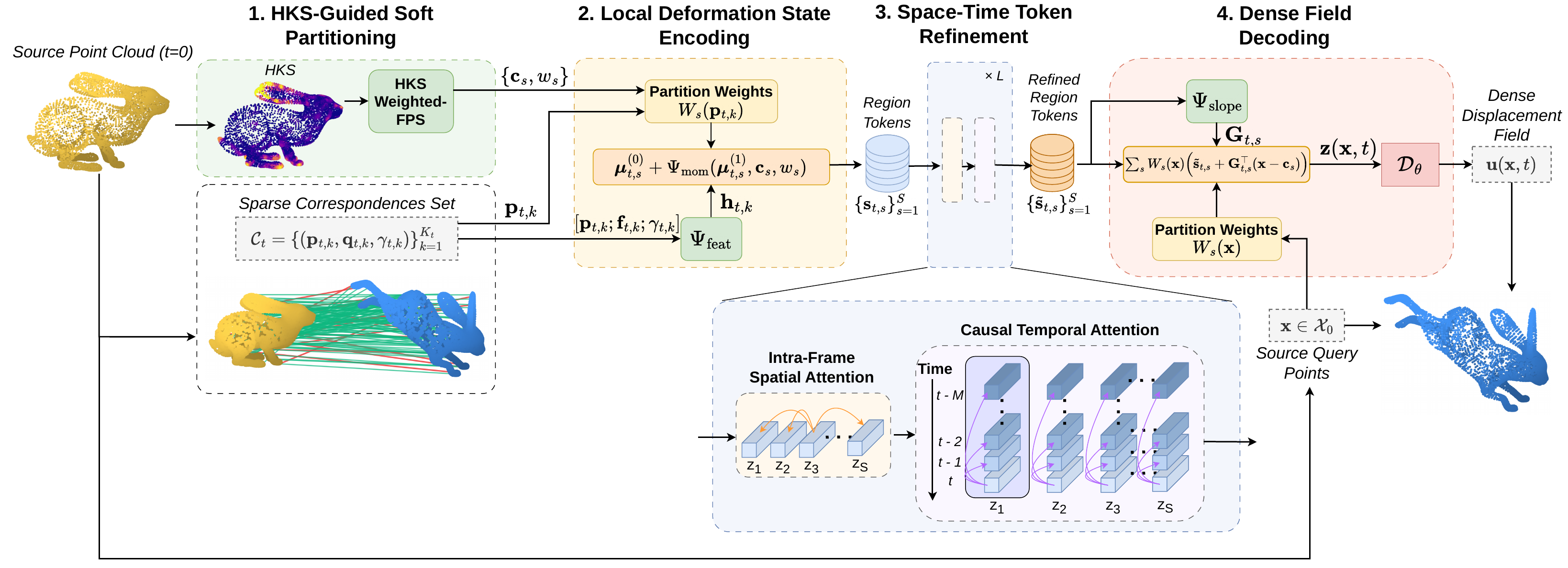}
    \caption{\textbf{Overview of 4D-FAR.} Given a fixed source point cloud $\mathcal{X}_0$ and sparse per-frame correspondences $\mathcal{C}_t$, 4D-FAR reconstructs a dense displacement field $\mathbf{u}(\mathbf{x}, t)$: 
\textbf{(1) HKS-Guided Soft Partitioning:} HKS-weighted FPS decomposes the source $\mathcal{X}_0$ into $S$ soft partitions anchored at $\{\mathbf{c}_s, w_s\}$, yielding membership weights $W_s(\cdot)$
\textbf{(2) Local Deformation State Encoding:} At each frame, sparse matches are embedded via $\Psi_{\text{feat}}$ and aggregated within each soft partition using weighted zero- and first-order spatial moments ($\boldsymbol{\mu}_{t,s}^{(0)}, \boldsymbol{\mu}_{t,s}^{(1)}$) to form region tokens $\{\mathbf{s}_{t,s}\}_{s=1}^S$. 
\textbf{(3) Space-Time Token Refinement:} Intra-frame spatial attention and causal temporal attention exchange context to yield refined tokens $\{\tilde{\mathbf{s}}_{t,s}\}_{s=1}^S$. 
\textbf{(4) Dense Field Decoding:} Each refined token predicts a local spatial gradient $\mathbf{G}_{t,s}$ via $\Psi_{\text{slope}}$; local linear latent fields are blended across partitions via $W_s(\mathbf{x})$ into $\mathbf{z}(\mathbf{x}, t)$ and decoded by $\mathcal{D}_\theta$ into dense displacements $\mathbf{u}(\mathbf{x}, t)$.}
    \label{fig:architecture}
\end{figure*}

In this section, we introduce 4D-FAR, a feed-forward architecture for reconstructing dense deformation fields from sparse point correspondences between a fixed source surface and a sequence of target point clouds (see \autoref{fig:architecture}). 4D-FAR operates in four stages: 
(1) \emph{HKS-Guided Soft Source Partitioning:} We decompose the source geometry into soft, overlapping regions driven by HKS, which define continuous per-point region membership weights. 
(2) \emph{Local Deformation State Encoding:} Within each region, sparse displacement vectors are pooled using weighted zero- and first-order spatial moments relative to the region centroid, yielding a region token.
(3) \emph{Space-Time Tokens Refinement:} A factorized spatio-temporal attention module updates these region tokens by exchanging context across regions and frames. 
(4) \emph{Dense Field Decoding:} Each updated region token parameterizes a local linear latent field around its centroid; for any source point, we interpolate these local fields via its HKS membership weights to obtain a unified per-point latent code, which a residual MLP decodes into a dense 3D displacement field.


\subsection{Problem Formulation}
\label{subsec:problem_formulation}

Let $\mathcal{X}_0=\{\mathbf{x}_i\in\mathbb{R}^3\}_{i=1}^{N_0}$ denote a source point cloud observed at frame $t=0$. Over a sequence of $T$ subsequent frames, the underlying geometry undergoes non-rigid deformation. At each frame $t\in\{1,\ldots,T\}$, a correspondence extractor provides a set of $K_t$ sparse correspondences relative to the source $\mathcal{X}_0$:
\begin{equation}
    \mathcal{C}_t=\left\{\left(\mathbf{p}_{t,k},\, \mathbf{q}_{t,k},\, \gamma_{t,k}\right)\right\}_{k=1}^{K_t},
\end{equation}
where $\mathbf{p}_{t,k} \in \mathcal{X}_0$ is a matched source point, $\mathbf{q}_{t,k} \in \mathbb{R}^3$ is its corresponding target position at frame $t$, and $\gamma_{t,k}\in[0,1]$ is the match confidence. Each correspondence defines a displacement $\mathbf{f}_{t,k}=\mathbf{q}_{t,k}-\mathbf{p}_{t,k}$.

Our goal is to estimate a spatially continuous, time-varying displacement field $\mathbf{u}:\mathbb{R}^3\times\{1,\ldots,T\}\rightarrow\mathbb{R}^3$ from these sparse observations, which maps any source coordinate $\mathbf{x}$ to its deformed position $\mathbf{x}_{t}$ at frame $t$ via $\mathbf{x}_{t} = \mathbf{x} + \mathbf{u}(\mathbf{x}, t).$
Evaluating $\mathbf{u}(\mathbf{x}_i, t)$ across all $\mathbf{x}_i$ yields dense per-point displacements, including in surface regions without input correspondences.


\subsection{HKS-Guided Soft Partitioning}
\label{subsec:partitioning}

To aggregate sparse correspondences, we decompose the source into $S$ soft, overlapping partitions with $s \in \{1, .., S\}$. As different regions of a shape exhibit varying geometric complexity, we introduce a geometry-aware partitioning scheme driven by HKS~\cite{sun2009concise}. Our approach first samples partition centroids with a density adaptive to intrinsic curvature, and then defines continuous region membership fields with a learnable spatial scale (\textbf{(1)} in \autoref{fig:architecture}).

\paragraph{HKS-Guided Centroid Sampling.}
Given the fixed source point cloud $\mathcal{X}_0$, we compute the multi-scale HKS~\cite{sun2009concise} at each point from the leading non-trivial eigenpairs of its discrete Laplace-Beltrami operator~\cite{belkin2008discrete}. We summarize the multi-scale HKS descriptor at each point $\mathbf{x}_i$ by taking its normalized $\ell_2$-norm across diffusion times, yielding a strictly positive geometric complexity weight $w(\mathbf{x}_i) \in \mathbb{R}^+$. Because heat diffuses more slowly out of high-curvature areas and articulated extremities than across flat surfaces, points in these geometrically complex regions retain higher heat energy and receive larger weights. We then sample $S$ partition centroids $\{\mathbf{c}_s\}_{s=1}^{S} \subset \mathcal{X}_0$ via Weighted Farthest Point Sampling (WFPS), iteratively selecting the point that maximizes the HKS-weighted Euclidean distance to previously sampled centroids:
\begin{equation}
    \mathbf{c}_s = \arg\max_{\mathbf{x} \in \mathcal{X}_0} \, w(\mathbf{x})^\alpha \min_{1 \le j < s} \|\mathbf{x} - \mathbf{c}_j\|_2,
\end{equation}
where $\alpha \ge 0$ controls the spectral bias (recovering standard Farthest Point Sampling (FPS) for $\alpha = 0$). Since $\mathcal{X}_0$ is fixed across the sequence, spectral computation and WFPS are performed once offline with zero runtime overhead.

\paragraph{Soft Membership Fields with Learnable Scale.}
Each centroid $\mathbf{c}_s$, together with its complexity weight $w_s = w(\mathbf{c}_s)$, anchors a soft partition on $\mathcal{X}_0$. For any point $\mathbf{x}$, we define its continuous membership weight $W_s(\mathbf{x})$ to partition $s$ via a scaled softmax over squared Euclidean distances:
\begin{equation}
    W_s(\mathbf{x}) = \frac{\exp\!\left(-\tau \, w_s^\alpha \|\mathbf{x} - \mathbf{c}_s\|_2^2\right)}{\sum_{j=1}^{S} \exp\!\left(-\tau \, w_j^\alpha \|\mathbf{x} - \mathbf{c}_j\|_2^2\right)},
    \label{eq:soft_voronoi}
\end{equation}
where $\tau > 0$ is a global learnable temperature parameter. Learning $\tau$ end-to-end allows the network to dynamically adjust the spatial support of the partitions. 
The factor $w_s^\alpha$ adapts each partition's size to the local sampling density, producing compact regions on densely sampled areas and broader ones over smooth areas. By construction, $\{W_s(\mathbf{x})\}_{s=1}^{S}$ forms a smooth partition of unity over $\mathbb{R}^3$, satisfying $W_s(\mathbf{x}) > 0$ and $\sum_{s=1}^{S} W_s(\mathbf{x}) = 1$.

\subsection{Local Deformation State Encoding}
\label{subsec:moment_aggregation}

At each frame $t$, we aggregate the unordered correspondence set $\mathcal{C}_t$ into $S$ compact region tokens $\{\mathbf{s}_{t,s} \in \mathbb{R}^D\}_{s=1}^S$. To encode each partition's deformation state, we first embed each correspondence into a latent feature space and then pool these features via both zero- and first-order spatial moments around each partition centroid (\textbf{(2)} in \autoref{fig:architecture}).

\paragraph{Point Correspondence Embedding.}
Each correspondence $k$ at frame $t$ is characterized by its source coordinate $\mathbf{p}_{t,k} \in \mathbb{R}^3$, displacement vector $\mathbf{f}_{t,k} \in \mathbb{R}^3$, and match confidence $\gamma_{t,k} \in [0, 1]$. We lift this 7D descriptor into a latent feature vector $\mathbf{h}_{t,k} \in \mathbb{R}^D$ via an MLP $\Psi_{\mathrm{feat}}$:
$\mathbf{h}_{t,k} = \Psi_{\mathrm{feat}}\!\left([\mathbf{p}_{t,k};\, \mathbf{f}_{t,k};\, \gamma_{t,k}]\right).$

\paragraph{Zero- and First-Order Moment Pooling.}
Let $W_{t,k,s} = W_s(\mathbf{p}_{t,k})$ denote the membership weight of match $k$ in partition $s$, and let $m_{t,s} = \sum_{k=1}^{K_t} W_{t,k,s} + \epsilon$ be the corresponding partition mass, with $\epsilon > 0$ a small constant for numerical stability when a region contains few or no matches. We first compute the zero-order spatial moment $\boldsymbol{\mu}_{t,s}^{(0)} \in \mathbb{R}^{D}$ as the weighted mean of the correspondence features within partition $s$:
\begin{equation}
    \boldsymbol{\mu}_{t,s}^{(0)} = \frac{1}{m_{t,s}} \sum_{k=1}^{K_t} W_{t,k,s} \, \mathbf{h}_{t,k}.
\end{equation}
To capture how these features vary around the centroid $\mathbf{c}_s$, we also compute the first-order spatial moment $\boldsymbol{\mu}_{t,s}^{(1)} \in \mathbb{R}^{3 \times D}$ via the weighted outer product between relative point offsets and correspondence features:
\begin{equation}
    \boldsymbol{\mu}_{t,s}^{(1)} = \frac{1}{m_{t,s}} \sum_{k=1}^{K_t} W_{t,k,s} \left(\mathbf{p}_{t,k} - \mathbf{c}_s\right) \otimes \mathbf{h}_{t,k},
\end{equation}
where $\otimes$ denotes the outer product.
Finally, we vectorize $\boldsymbol{\mu}_{t,s}^{(1)}$ into $\mathbb{R}^{3D}$, concatenate it with the centroid coordinate $\mathbf{c}_s$ and complexity weight $w_s$ to explicitly condition on partition location and spatial scale, and fuse it with the zero-order moment via a residual MLP $\Psi_{\mathrm{mom}}$:
\begin{equation}
    \mathbf{s}_{t,s} = \boldsymbol{\mu}_{t,s}^{(0)} + \Psi_{\mathrm{mom}}\!\left([\operatorname{vec}(\boldsymbol{\mu}_{t,s}^{(1)});\, \mathbf{c}_s;\, w_s]\right).
\end{equation}

\subsection{Space-Time Tokens Refinement}
\label{subsec:spatio_temporal_attention}

While the region tokens $\{\mathbf{s}_{t,s}\}$ encode local correspondence structure within each partition independently, input matches are often sparse, non-uniformly distributed, and corrupted by outliers. Consequently, some partitions may lack reliable motion observations at a given frame. To propagate context within regions and enforce temporal coherence across the sequence, we refine the tokens through $L$ factorized space-time attention blocks (\textbf{(3)} in \autoref{fig:architecture}).
We first apply Layer Normalization ($\operatorname{LN}$) to the initial tokens $\mathbf{s}_{t,s}$ and add a sinusoidal temporal positional encoding $\mathbf{e}_t^{\mathrm{time}} \in \mathbb{R}^D$:
$
    \mathbf{z}_{t,s}^{(0)} = \operatorname{LN}(\mathbf{s}_{t,s}) + \mathbf{e}_t^{\mathrm{time}}.
$
Stacking the tokens across all $T$ frames and $S$ partitions into a tensor $\mathbf{Z}^{(0)} \in \mathbb{R}^{T \times S \times D}$, each block $\ell \in \{1, \ldots, L\}$ updates $\mathbf{Z}^{(\ell-1)}$ via two stages:
\begin{enumerate}
    \item \textbf{Intra-frame spatial attention:} Multi-head self-attention ($\operatorname{MHSA}_{\mathrm{sp}}$) operates across all $S$ tokens within each frame $t$ independently, allowing information exchange within the different spatial partitions:
    \begin{equation}
        \mathbf{Y}_{t,:}^{(\ell)} = \operatorname{LN}\!\left(\mathbf{Z}_{t,:}^{(\ell-1)} + \operatorname{MHSA}_{\mathrm{sp}}^{(\ell)}\!\left(\mathbf{Z}_{t,:}^{(\ell-1)}\right)\right).
    \end{equation}
    \item \textbf{Causal temporal attention:} $\operatorname{MHSA}_{\mathrm{tmp}, M}$ operates along the temporal axis for each partition $s$ independently, restricting each token at frame $t$ to a causal window of $M$ preceding frames $\{\max(1, t - M + 1), \ldots, t\}$ to enable online inference and bound complexity:
    \begin{equation}
        \mathbf{Z}_{:,s}^{(\ell)} = \operatorname{LN}\!\left(\mathbf{Y}_{:,s}^{(\ell)} + \operatorname{MHSA}_{\mathrm{tmp}, M}^{(\ell)}\!\left(\mathbf{Y}_{:,s}^{(\ell)}\right)\right).
    \end{equation}
\end{enumerate}
Factorizing self-attention across space and time reduces the per-layer computational complexity from $\mathcal{O}(T^2 S^2)$ to $\mathcal{O}(T S^2 + T M S)$. After $L$ blocks, skip connections from both the initial attention state $\mathbf{z}_{t,s}^{(0)}$ and the unnormalized token $\mathbf{s}_{t,s}$ yield the refined region token $\widetilde{\mathbf{s}}_{t,s} \in \mathbb{R}^D$:
\begin{equation}
    \widetilde{\mathbf{s}}_{t,s} = \operatorname{LN}\!\left(\mathbf{z}_{t,s}^{(L)} + \mathbf{z}_{t,s}^{(0)}\right) + \mathbf{s}_{t,s}.
\end{equation}

\subsection{Dense Field Decoding}
\label{subsec:field_decoding}

To reconstruct the continuous deformation field at any query coordinate $\mathbf{x}$, we decode the refined region tokens $\{\widetilde{\mathbf{s}}_{t,s}\}_{s=1}^S$ using a local first-order spatial expansion around each centroid and blend them across space (\textbf{(4)} in \autoref{fig:architecture}).

For each refined token $\widetilde{\mathbf{s}}_{t,s}$, an MLP head $\Psi_{\mathrm{slope}}$ predicts a local spatial gradient $\mathbf{G}_{t,s} \in \mathbb{R}^{3 \times D}$:
\begin{equation}
    \mathbf{G}_{t,s} = \Psi_{\mathrm{slope}}(\widetilde{\mathbf{s}}_{t,s}).
\end{equation}
Each partition $s$ thus defines a locally linear latent field $\widetilde{\mathbf{s}}_{t,s} + \mathbf{G}_{t,s}^\top (\mathbf{x} - \mathbf{c}_s)$ centered at $\mathbf{c}_s$. Interpolating these local fields via the continuous membership weights $W_s(\mathbf{x})$ from Eq.~\eqref{eq:soft_voronoi} yields the point-wise latent feature $\mathbf{z}(\mathbf{x}, t) \in \mathbb{R}^D$:
\begin{equation}
    \mathbf{z}(\mathbf{x}, t) = \sum_{s=1}^{S} W_s(\mathbf{x}) \left( \widetilde{\mathbf{s}}_{t,s} + \mathbf{G}_{t,s}^\top (\mathbf{x} - \mathbf{c}_s) \right).
    \label{eq:taylor_deslicing}
\end{equation}
Incorporating the first-order linear term $\mathbf{G}_{t,s}^\top (\mathbf{x} - \mathbf{c}_s)$ enables each partition to model intra-region affine variations directly in latent space, rather than relying solely on cross-partition weight interpolation to capture spatial changes.

Finally, a shared residual MLP decoder $\mathcal{D}_\theta$ maps the interpolated latent feature $\mathbf{z}(\mathbf{x}, t)$ to the 3D displacement vector at frame $t$:
\begin{equation}
    \mathbf{u}(\mathbf{x}, t) = \mathcal{D}_\theta\big(\mathbf{z}(\mathbf{x}, t)\big).
\end{equation}

\subsection{\texorpdfstring{$\bm{SE(3)}$-Equivariance}{SE(3)-Equivariance} via Frame Averaging}
\label{subsec:frame_averaging}

Because raw 3D coordinates and displacements depend on the global rigid pose of the scene, we wrap 4D-FAR in a PCA-based Frame Averaging framework~\cite{puny2021frame} to guarantee $\mathrm{SE}(3)$-equivariance.

Given the static source point cloud $\mathcal{X}_0$, we compute its centroid $\overline{\mathbf{x}}_0$ and principal axes via PCA. For shapes with distinct eigenvalues, enforcing a right-handed orientation ($\det = +1$) over the eigenvector sign ambiguities yields four canonical rotation matrices $\mathcal{F}(\mathcal{X}_0) = \{\mathbf{R}_m\}_{m=1}^{4} \subset \mathrm{SO}(3)$. For each frame $\mathbf{R}_m$, we canonicalize all input coordinates via $\mathbf{x} \mapsto \mathbf{R}_m^\top(\mathbf{x} - \overline{\mathbf{x}}_0)$ and displacements via $\mathbf{f}_{t,k} \mapsto \mathbf{R}_m^\top \mathbf{f}_{t,k}$ (whereas HKS weights and partition assignments are intrinsically $\mathrm{SE}(3)$-invariant). 4D-FAR then predicts canonical displacements $\hat{\mathbf{u}}_m(\mathbf{x}, t)$, which are rotated back to the world frame and averaged:
\begin{equation}
    \mathbf{u}_{\mathrm{eq}}(\mathbf{x}, t) = \frac{1}{4} \sum_{m=1}^{4} \mathbf{R}_m \, \hat{\mathbf{u}}_m(\mathbf{x}, t).
\end{equation}
During training, we employ stochastic frame averaging~\cite{puny2021frame} by sampling a single random frame $\mathbf{R}_m \in \mathcal{F}(\mathcal{X}_0)$ per iteration with no computational overhead, while at inference we evaluate all four frames in a single batched forward pass.

\subsection{Training Objective}
\label{subsec:loss_functions}

We train 4D-FAR by supervising the predicted dense trajectories against ground-truth target positions $\tilde{\mathbf{x}}_{t,i} \in \mathbb{R}^3$. Specifically, let $\hat{\mathbf{x}}_{t,i} = \mathbf{x}_i + \mathbf{u}_{\mathrm{eq}}(\mathbf{x}_i,t)$ denote the predicted position of source point $\mathbf{x}_i \in \mathcal{X}_0$ at frame $t$, and let $e_{t,i} = \|\hat{\mathbf{x}}_{t,i} - \tilde{\mathbf{x}}_{t,i}\|_2$ denote the corresponding Euclidean reconstruction error. We optimize a trajectory reconstruction objective combining squared $\ell_2$ and Charbonnier losses~\cite{charbonnier1994two}:
\begin{equation}
\mathcal{L} = \frac{1}{TN_0} \sum_{t=1}^{T} \sum_{i=1}^{N_0} \left( e_{t,i}^2 + \lambda_{\mathrm{c}} \left(\sqrt{e_{t,i}^2 + \epsilon_{\mathrm{c}}^2} - \epsilon_{\mathrm{c}}\right) \right),
\end{equation}
where $\lambda_{\mathrm{c}} > 0$ balances the two terms and $\epsilon_{\mathrm{c}} > 0$ controls the Charbonnier penalty's transition from quadratic to approximately linear behavior. At inference, dense trajectories are recovered in a single forward pass.
\section{Experiments and results}

\subsection{Datasets and Implementation Details}
\label{subsec:datasets}

We train and evaluate on the animal and humanoid subsets of DeformingThings4D~\cite{li20214dcomplete}, denoted as \textbf{DT4D-A} and \textbf{DT4D-H}, respectively. The dataset contains synthetic sequences of non-rigid motion. After excluding sequences with corrupted mesh vertices, we partition each subset into 70\% training, 15\% validation, and 15\% test subsets. Point clouds are constructed by sampling $N=8{,}000$ mesh vertices.
We additionally evaluate zero-shot cross-dataset generalization on \textbf{CAPE}~\cite{ma2020learning}, which provides registered mesh sequences of clothed humans captured from real scans. Across all datasets, we center and isotropically scale each source point cloud to fit within the unit sphere, applying the same transformation to all target frames.

\paragraph{Implementation Details.}
Each training sequence chunk comprises a source frame and $T=50$ target frames. 4D-FAR employs $S=256$ soft region tokens of latent dimension $D=128$, sampled via HKS-guided WFPS with spectral bias $\alpha = 0.3$. The backbone consists of $L=6$ factorized space-time attention blocks with $H=8$ attention heads and a causal temporal window of $M=10$ frames. Further details on the network architecture can be found in \autoref{sec:supp_architecture}. Models are optimized with AdamW~\cite{loshchilov2018decoupled} (weight decay $10^{-5}$, batch size 4). The learning rate starts at $10^{-3}$ and follows a cosine annealing decay to $5 \times 10^{-5}$ for 2,500 epochs. Experiments are implemented in PyTorch and executed on NVIDIA RTX 5090 GPUs, requiring a peak VRAM of 2\,GB for sliding-window online inference.

\subsection{Evaluation Protocol}
\label{subsec:evaluation_protocol}

For fair evaluation, all learnable correspondence extractors, deformation models, and learning-based baselines are retrained from scratch on our DT4D-A and DT4D-H splits.
We obtain sparse source-to-target correspondences using two different correspondence extractors: GeoTransformer~\cite{qin2023geotransformer} and Lepard~\cite{li2022lepard} (correspondence quality results in \autoref{sec:corr_quality}). The number of matches varies across frames and between extractors. Using these correspondences, we train each model separately on DT4D-A and DT4D-H, and evaluate them in a zero-shot setting across three challenging scenarios: Gaussian noise on the target with $\sigma = 0.01$ and $\sigma = 0.03$, and $50\%$ partial occlusion on the target, evaluating a full-to-partial registration setting. To test occlusion performance, we retain the source intact and bisect target point clouds across all sequences along a source-PCA plane spanned by the first two eigenvectors through the centroid. Finally, to evaluate cross-dataset generalization, clean DT4D-H-trained extractors and models are tested zero-shot on CAPE.

\paragraph{Baselines.}
We compare against other correspondence-based methods, namely inverse-distance weighting (IDW)~\cite{shepard1968two}, radial basis function interpolation (RBF)~\cite{de2007mesh}, Nonrigid ICP (NICP)~\cite{amberg2007optimal}, Neural Deformation Pyramid (NDP)~\cite{li2022non}, and GraphSCNet~\cite{qin2023deep}. These methods receive the same matches within each extractor setting. Separately, we report NICP, NDP, Neural Scene Flow Prior (NSFP)~\cite{li2021neural}, and ERNet~\cite{he2025ernet} as standalone baselines without externally estimated correspondences.

\paragraph{Metrics.} We report the average trajectory $L_1$ error ($\mathrm{ATE}$) and evaluate accuracy via $\delta_{0.01}$ and $\delta_{0.05}$, which denote the percentage of points with Euclidean position error below $0.01$ and $0.05$ normalized units, respectively. We evaluate $SE(3)$-equivariance via $\epsilon_{\mathrm{eq}} = \|f(g(X)) - g(f(X))\|_2$ under random rigid transformations $g \in SE(3)$. All errors are computed in normalized coordinates.

\subsection{Results}
\label{subsec:registration_results}
\begin{table*}[!htbp]
\centering
\caption{Quantitative results under varying noise levels ($\sigma$) and 50\% occlusion on DT4D-A. Metrics: ATE ($\times 10^{-2}$, $\downarrow$), $\delta_{0.01}/\delta_{0.05}$ ($\%$, $\uparrow$), Online Inference Time (ms, $\downarrow$), and Equivariance Error $\epsilon_{\text{eq}}$ ($\times 10^{-2}$, $\downarrow$) under test-time random $SE(3)$ transformations (omitted for per-pair test-time optimization methods, denoted as TTO). \textbf{Bold}: best overall; \underline{underlined}: best per correspondence type.}
\label{tab:results_dt4d_a}
\footnotesize
\renewcommand{\arraystretch}{0.88}
\setlength{\tabcolsep}{3.5pt}
\begin{tabular}{l|ccc|ccc|ccc||ccc|c|c}
\toprule
& \multicolumn{3}{c|}{$\sigma = 0$} & \multicolumn{3}{c|}{$\sigma = 0.01$} & \multicolumn{3}{c||}{$\sigma = 0.03$} & \multicolumn{3}{c|}{Occlusion 50\%} & Time & $SE(3)$ \\
\cmidrule(lr){2-4} \cmidrule(lr){5-7} \cmidrule(lr){8-10} \cmidrule(lr){11-13} 
Method & ATE$_{\downarrow}$ & $\delta_{0.01{\uparrow}}$ & $\delta_{0.05{\uparrow}}$ & ATE$_{\downarrow}$ & $\delta_{0.01{\uparrow}}$ & $\delta_{0.05{\uparrow}}$ & ATE$_{\downarrow}$ & $\delta_{0.01{\uparrow}}$ & $\delta_{0.05{\uparrow}}$ & ATE$_{\downarrow}$ & $\delta_{0.01{\uparrow}}$ & $\delta_{0.05{\uparrow}}$ & (ms)$_{\downarrow}$ & $\epsilon_{\text{eq}{\downarrow}}$ \\
\midrule
\multicolumn{13}{l|}{\textit{GeoTransformer \cite{qin2023geotransformer}}} & 54 \\
+ IDW \cite{shepard1968two}     & 2.54 & 55.14 & 92.42 & 6.44 & 19.86 & 73.57 & 11.94 & 3.79 & 46.19 & 8.43 & 42.98 & 72.63 & + 2 & 0.00 \\
+ RBF \cite{de2007mesh}         & 1.96 & 69.19 & 93.96 & 5.89 & 22.79 & 77.81 & 10.74 & 4.82 & \underline{56.32} & \underline{5.27} & 54.54 & 80.80 & + 35 & 0.00 \\
+ NICP \cite{amberg2007optimal} & 1.92 & 68.69 & 95.58 & 4.49 & 13.35 & 88.76 & 11.28 & 3.11 & 36.34 & 8.56 & 37.51 & 71.92 & + 418 & TTO \\
+ NDP \cite{li2022non}          & 2.03 & 64.81 & 95.55 & 4.86 & 35.23 & 82.36 & 9.93 & 4.67 & 55.15 & 6.81 & 48.09 & 77.60 & + 1523 & TTO \\
+ GraphSCNet \cite{qin2023deep} & 1.74 & 74.04 & 95.79 & 4.47 & 13.67 & 88.81 & 11.36 & 3.10 & 36.08 & 9.65 & 37.75 & 72.04 & + 301 & 2.21 \\
+ \textbf{4D-FAR (Ours)}        & \underline{0.94} & \underline{86.46} & \underline{98.65} & \underline{2.53} & \underline{57.83} & \underline{93.70} & \underline{9.75} & \underline{5.84} & 55.13 & 5.76 & \underline{62.57} & \underline{81.66} & + 32 & 0.01 \\
\midrule
\multicolumn{13}{l|}{\textit{Lepard \cite{li2022lepard}}} & 55 \\
+ IDW \cite{shepard1968two}     & 1.75 & 52.20 & 98.82 & 3.26 & 33.64 & 92.43 & 5.59 & 18.31 & 80.23 & 7.81 & 36.87 & 78.12 & + 1 & 0.00 \\
+ RBF \cite{de2007mesh}         & 1.67 & 55.88 & 98.81 & 3.27 & 33.05 & 92.61 & 5.61 & 17.60 & 80.91 & 5.80 & 39.37 & 80.24 & + 4 & 0.00 \\
+ NICP \cite{amberg2007optimal} & 1.97 & 66.24 & 95.63 & 4.15 & 14.02 & 90.09 & 9.36 & 3.28 & 44.72 & 7.79 & 38.86 & 78.03 & + 188 & TTO \\
+ NDP \cite{li2022non}          & 1.59 & 65.76 & 98.47 & 2.94 & 50.96 & 92.46 & 5.50 & 27.18 & 79.80 & 7.05 & 43.57 & 78.40 & + 1705 & TTO \\
+ GraphSCNet \cite{qin2023deep} & 1.95 & 66.43 & 95.74 & 4.01 & 14.45 & 91.41 & 9.28 & 3.30 & 45.99 & 8.06 & 36.63 & 76.93 & + 214 & 2.57 \\
+ \textbf{4D-FAR (Ours)}        & \textbf{0.82} & \textbf{89.59} & \textbf{99.46} & \textbf{1.85} & \textbf{72.74} & \underline{96.12} & \textbf{4.37} & \textbf{40.50} & \textbf{83.99} & \textbf{5.02} & \textbf{61.96} & \textbf{85.32} & + 23 & 0.00 \\
\midrule
NICP \cite{amberg2007optimal}   & 10.56 & 39.92 & 64.59 & 11.32 & 8.99 & 64.82 & 14.31 & 0.82 & 37.64 & 19.66 & 9.98 & 31.36 & 561 & TTO \\
NDP \cite{li2022non}            & 7.23 & 60.75 & 81.74 & 8.63 & 12.80 & 80.98 & 11.83 & 1.49 & 52.97 & 19.23 & 21.30 & 46.36 & 2111 & TTO \\
NSFP~\cite{li2021neural}        & 3.80 & 64.84 & 89.42 & 4.88 & 46.84 & 86.10 & 11.47 & 1.37 & 47.30 & 17.54 & 22.85 & 47.24 & 3075 & TTO \\
ERNet~\cite{he2025ernet}        & 1.15 & 82.61 & 98.77 & 2.00 & 45.75 & \textbf{98.56} & 6.10 & 2.06 & 77.88 & 9.53 & 22.46 & 63.94 & 1029 & 45.48 \\
\bottomrule
\end{tabular}
\end{table*}

\begin{table*}[!htbp]
\centering
\caption{Quantitative results under varying noise levels ($\sigma$) and 50\% occlusion on DT4D-H. Metrics: ATE ($\times 10^{-2}$, $\downarrow$), $\delta_{0.01}/\delta_{0.05}$ ($\%$, $\uparrow$), Online Inference Time (ms, $\downarrow$), and Equivariance Error $\epsilon_{\text{eq}}$ ($\times 10^{-2}$, $\downarrow$) under test-time random $SE(3)$ transformations (omitted for per-pair test-time optimization methods, denoted as TTO). \textbf{Bold}: best overall; \underline{underlined}: best per correspondence type.}
\label{tab:results_dt4d_h}
\footnotesize
\renewcommand{\arraystretch}{0.88}
\setlength{\tabcolsep}{3.5pt}
\begin{tabular}{l|ccc|ccc|ccc||ccc|c|c}
\toprule
& \multicolumn{3}{c|}{$\sigma = 0$} & \multicolumn{3}{c|}{$\sigma = 0.01$} & \multicolumn{3}{c||}{$\sigma = 0.03$} & \multicolumn{3}{c|}{Occlusion 50\%} & Time & $SE(3)$ \\
\cmidrule(lr){2-4} \cmidrule(lr){5-7} \cmidrule(lr){8-10} \cmidrule(lr){11-13} 
Method & ATE$_{\downarrow}$ & $\delta_{0.01{\uparrow}}$ & $\delta_{0.05{\uparrow}}$ & ATE$_{\downarrow}$ & $\delta_{0.01{\uparrow}}$ & $\delta_{0.05{\uparrow}}$ & ATE$_{\downarrow}$ & $\delta_{0.01{\uparrow}}$ & $\delta_{0.05{\uparrow}}$ & ATE$_{\downarrow}$ & $\delta_{0.01{\uparrow}}$ & $\delta_{0.05{\uparrow}}$ & (ms)$_{\downarrow}$ & $\epsilon_{\text{eq}{\downarrow}}$ \\
\midrule
\multicolumn{13}{l|}{\textit{GeoTransformer \cite{qin2023geotransformer}}} & 54 \\
+ IDW \cite{shepard1968two}     & 5.87 & 43.85 & 84.31 & 10.50 & 13.18 & 62.40 & 13.20 & 2.58 & 50.29 & 11.66 & 40.14 & 67.53 & + 2 & 0.00 \\
+ RBF \cite{de2007mesh}         & 5.31 & 56.10 & 85.08 & 9.02 & 18.87 & 68.24 & 20.62 & 1.95 & 35.51 & 9.61 & 45.30 & 73.11 & + 35 & 0.00 \\
+ NICP \cite{amberg2007optimal} & 5.28 & 50.29 & 86.69 & 7.73 & 9.05 & 76.61 & 14.03 & 1.36 & 34.68 & 11.73 & 34.56 & 66.19 & + 418 & TTO \\
+ NDP \cite{li2022non}          & 5.61 & 45.35 & 86.19 & 9.24 & 23.19 & 69.55 & 11.44 & 5.78 & 64.91 & 10.67 & 38.14 & 71.41 & + 1523 & TTO \\
+ GraphSCNet \cite{qin2023deep} & 4.98 & 56.99 & 87.54 & 7.61 & 9.64 & 77.44 & 13.91 & 1.39 & 35.70 & 12.15 & 35.87 & 68.34 & + 301 & 1.84 \\
+ \textbf{4D-FAR (Ours)}        & \underline{3.78} & \underline{73.78} & \underline{92.92} & \underline{5.16} & \underline{43.85} & \underline{86.04} & \underline{9.65} & \underline{11.50} & \underline{73.52} & \underline{8.10} & \underline{53.25} & \underline{78.29} & + 32 & 0.02 \\
\midrule
\multicolumn{13}{l|}{\textit{Lepard \cite{li2022lepard}}} & 55 \\
+ IDW \cite{shepard1968two}     & 5.21 & 33.53 & 87.95 & 9.47 & 17.08 & 71.05 & 12.50 & 9.04 & 59.99 & 11.08 & 28.30 & 72.48 & + 1 & 0.00 \\
+ RBF \cite{de2007mesh}         & 5.08 & 38.05 & 88.19 & 9.44 & 16.95 & 71.96 & 12.28 & 8.72 & 61.50 & 11.58 & 28.10 & 69.57 & + 4 & 0.00 \\
+ NICP \cite{amberg2007optimal} & 4.87 & 47.13 & 84.14 & 9.34 & 7.15 & 67.63 & 14.66 & 1.34 & 32.03 & 10.95 & 29.80 & 73.54 & + 188 & TTO \\
+ NDP \cite{li2022non}          & 5.26 & 37.79 & 87.12 & 9.95 & 16.91 & 70.97 & 13.77 & 9.04 & 59.81 & 12.97 & 30.63 & 69.42 & + 1705 & TTO \\
+ GraphSCNet \cite{qin2023deep} & 3.47 & 52.12 & 89.47 & 6.79 & 9.78 & 81.75 & 13.37 & 1.44 & 38.23 & 10.31 & 29.87 & 73.37 & + 214 & 2.13 \\
+ \textbf{4D-FAR (Ours)}        & \textbf{2.45} & \textbf{72.74} & \textbf{95.30} & \textbf{4.92} & \textbf{47.69} & \underline{88.52} & \textbf{8.43} & \textbf{23.52} & \textbf{77.30} & \textbf{6.52} & \textbf{45.68} & \textbf{82.30} & + 23 & 0.00 \\
\midrule
NICP \cite{amberg2007optimal}   & 12.36 & 35.38 & 62.97 & 13.19 & 7.30 & 62.44 & 16.36 & 0.65 & 34.31 & 20.41 & 10.29 & 34.78 & 561 & TTO \\
NDP \cite{li2022non}            & 11.76 & 45.08 & 71.01 & 12.84 & 9.27 & 69.87 & 15.71 & 1.03 & 44.22 & 21.47 & 18.87 & 42.98 & 2111 & TTO \\
NSFP~\cite{li2021neural}        & 11.44 & 28.90 & 59.35 & 14.47 & 18.72 & 51.24 & 25.12 & 0.61 & 22.90 & 24.29 & 14.81 & 34.11 & 3075 & TTO \\
ERNet~\cite{he2025ernet}        & 5.71 & 59.49 & 90.35 & 6.37 & 33.17 & \textbf{89.55} & 9.96 & 2.16 & 73.78 & 12.86 & 11.26 & 55.99 & 1029 & 29.16 \\
\bottomrule
\end{tabular}
\end{table*}

\begin{figure*}[!htbp]
  \centering
  \resizebox{\textwidth}{!}{%
  \begin{tikzpicture}
    \node[anchor=north west, inner sep=0] at (0.00,0.00) {\includegraphics[width=1.70cm]{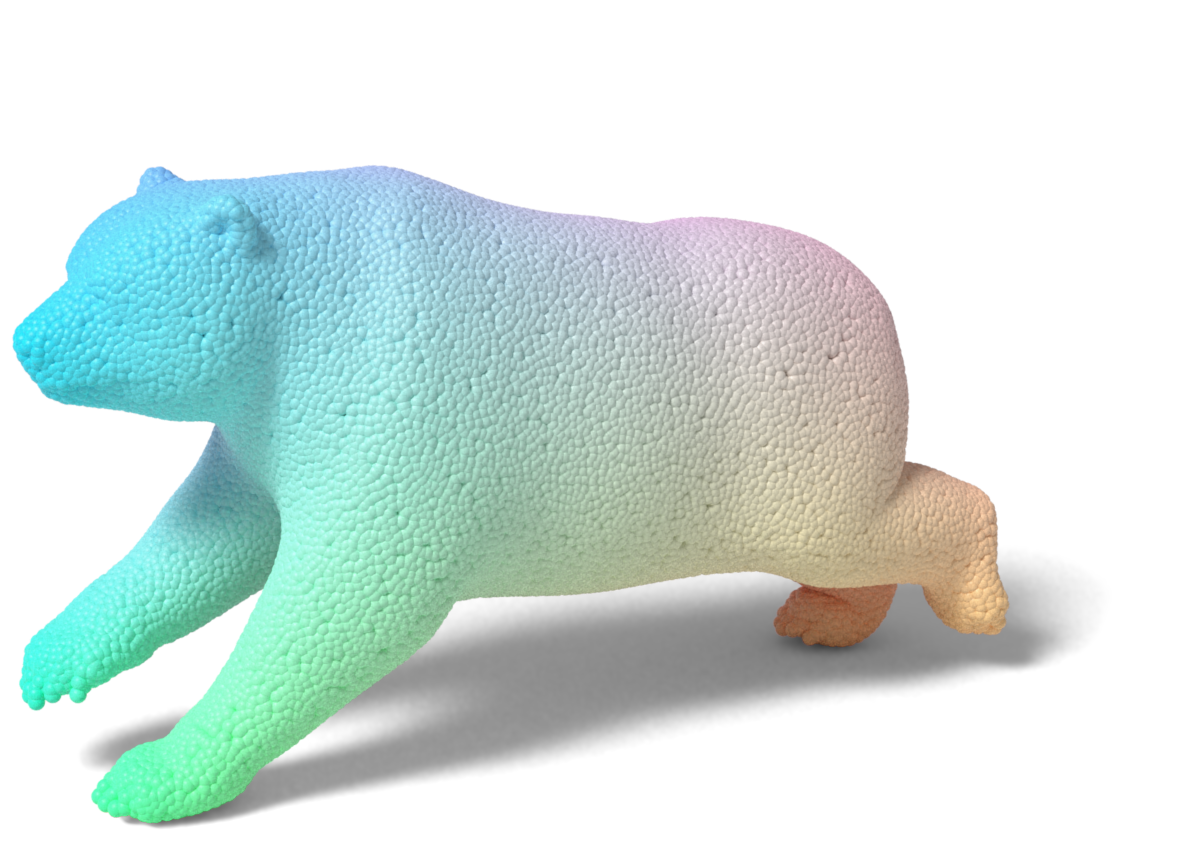}};
    \node[anchor=north west, inner sep=0] at (1.76,0.00) {\includegraphics[width=1.70cm]{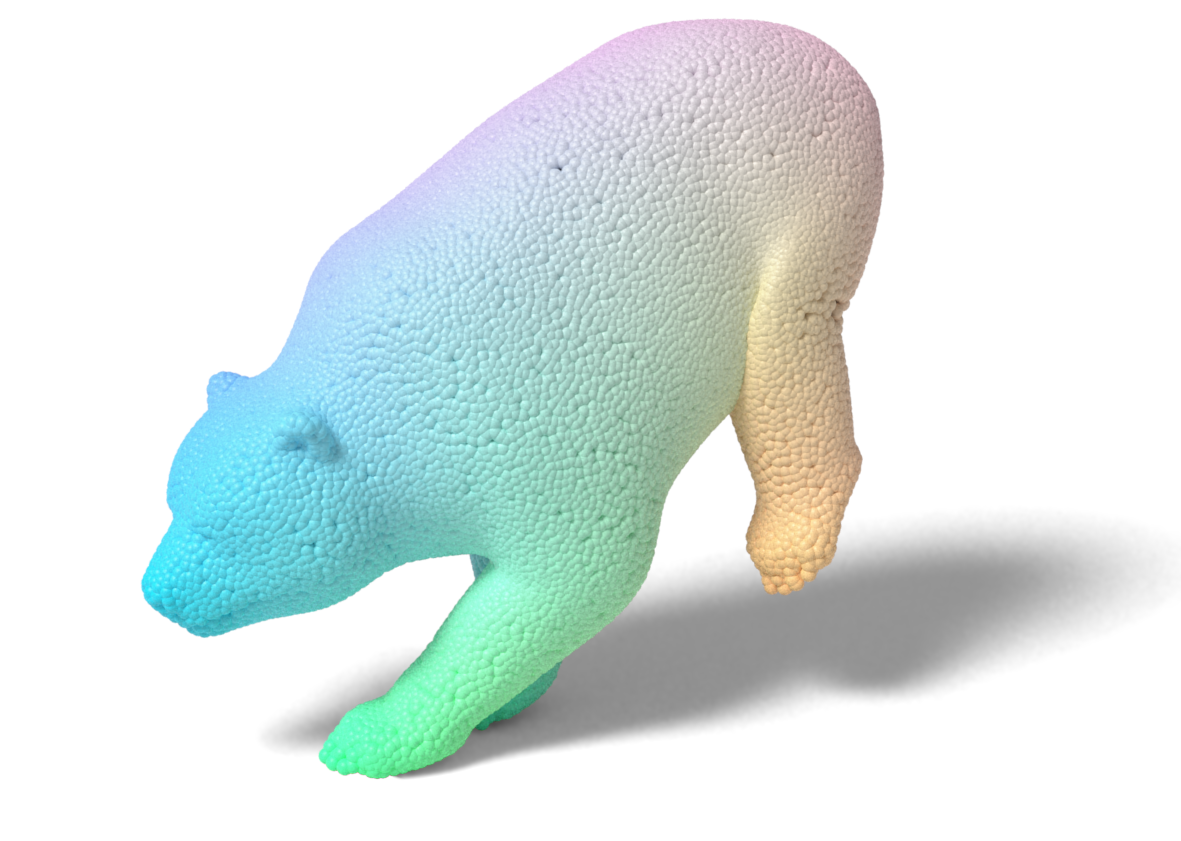}};
    \node[anchor=north west, inner sep=0] at (3.76,0.00) {\includegraphics[width=1.70cm]{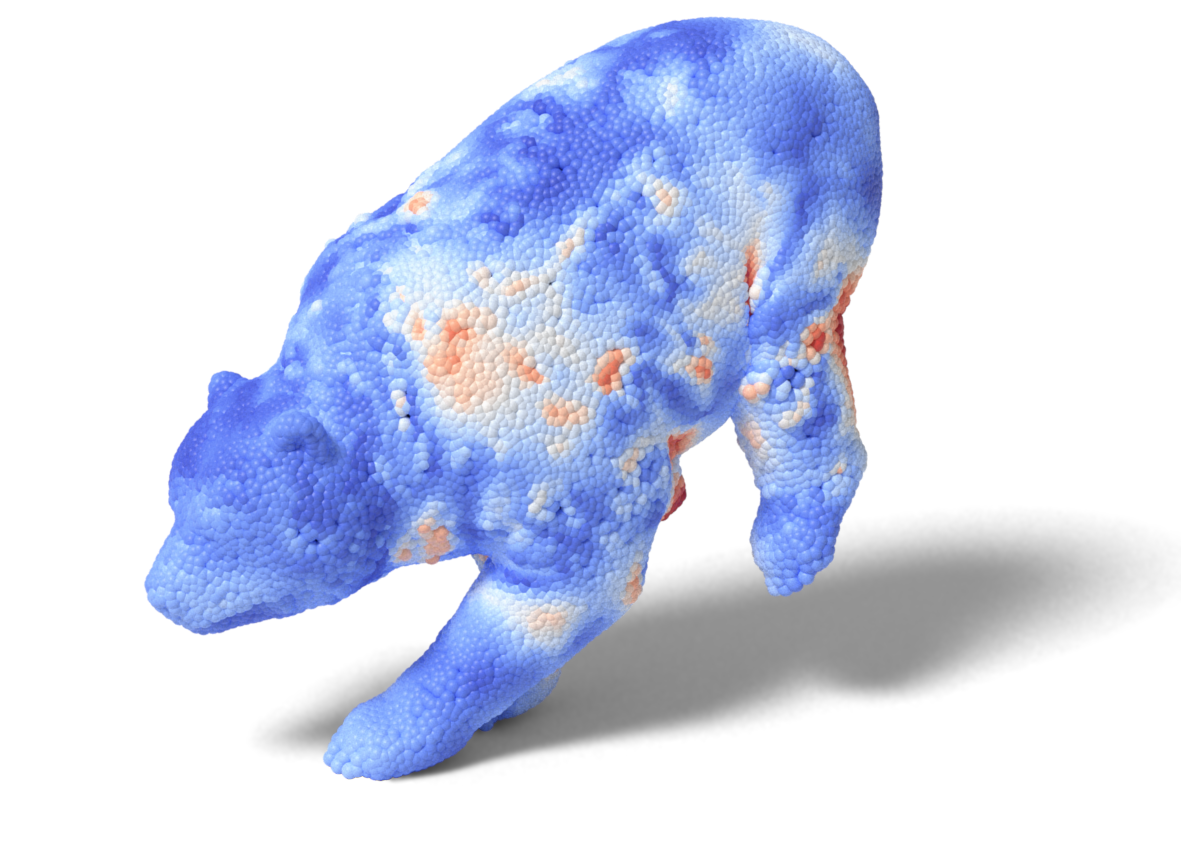}};
    \node[anchor=north west, inner sep=0] at (5.52,0.00) {\includegraphics[width=1.70cm]{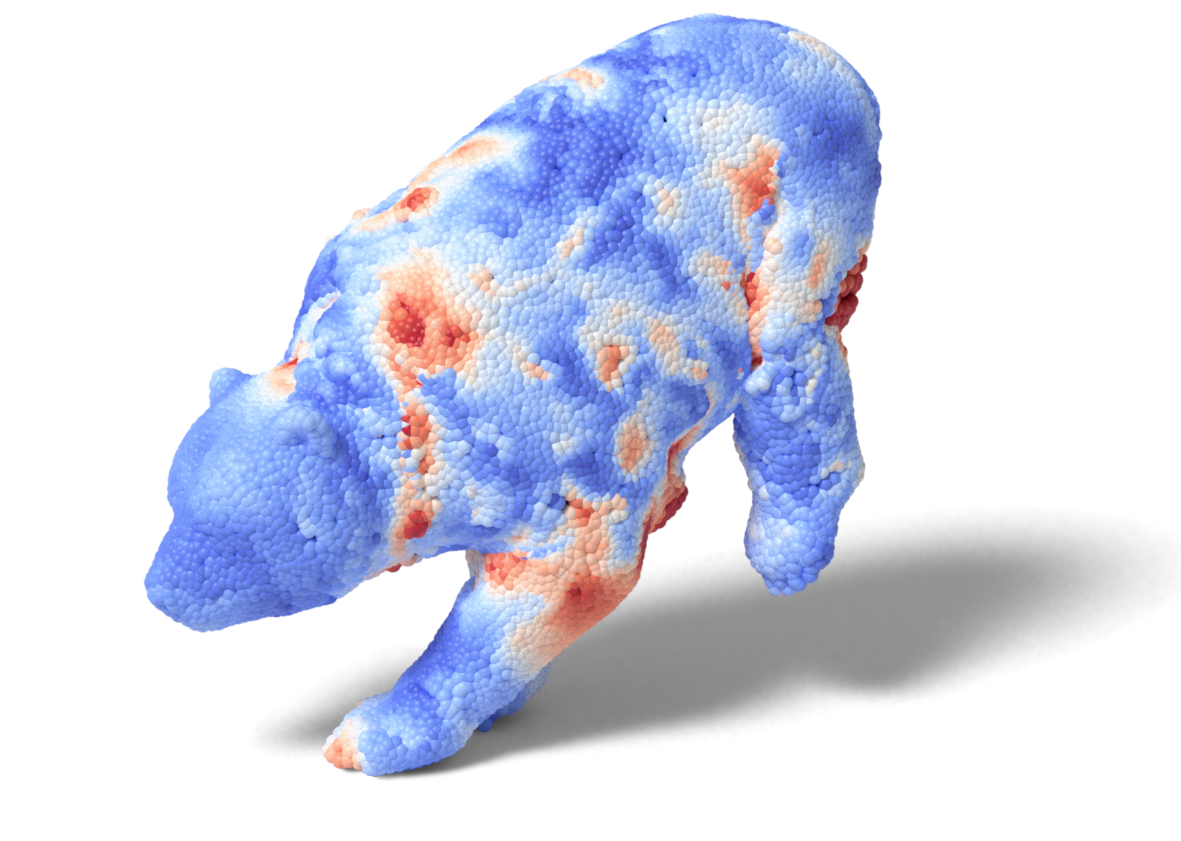}};
    \node[anchor=north west, inner sep=0] at (7.28,0.00) {\includegraphics[width=1.70cm]{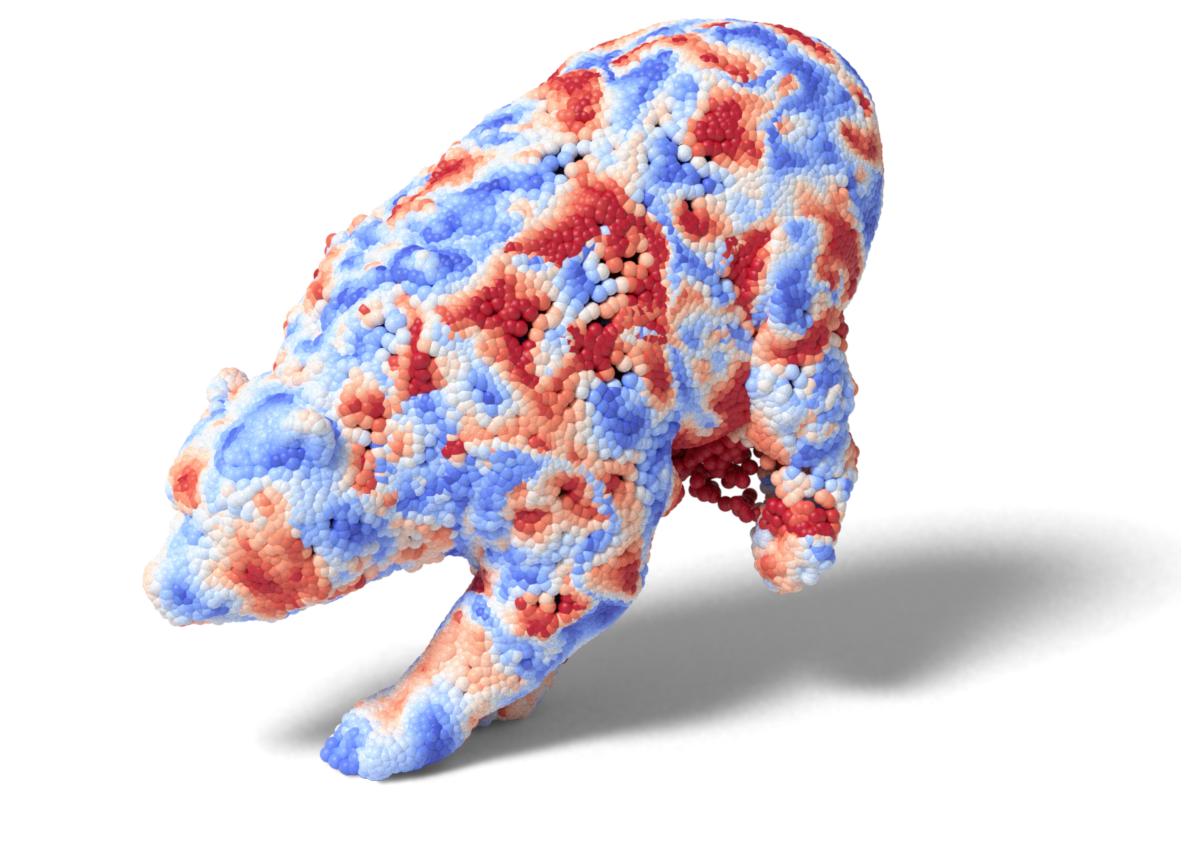}};
    \node[anchor=north west, inner sep=0] at (9.04,0.00) {\includegraphics[width=1.70cm]{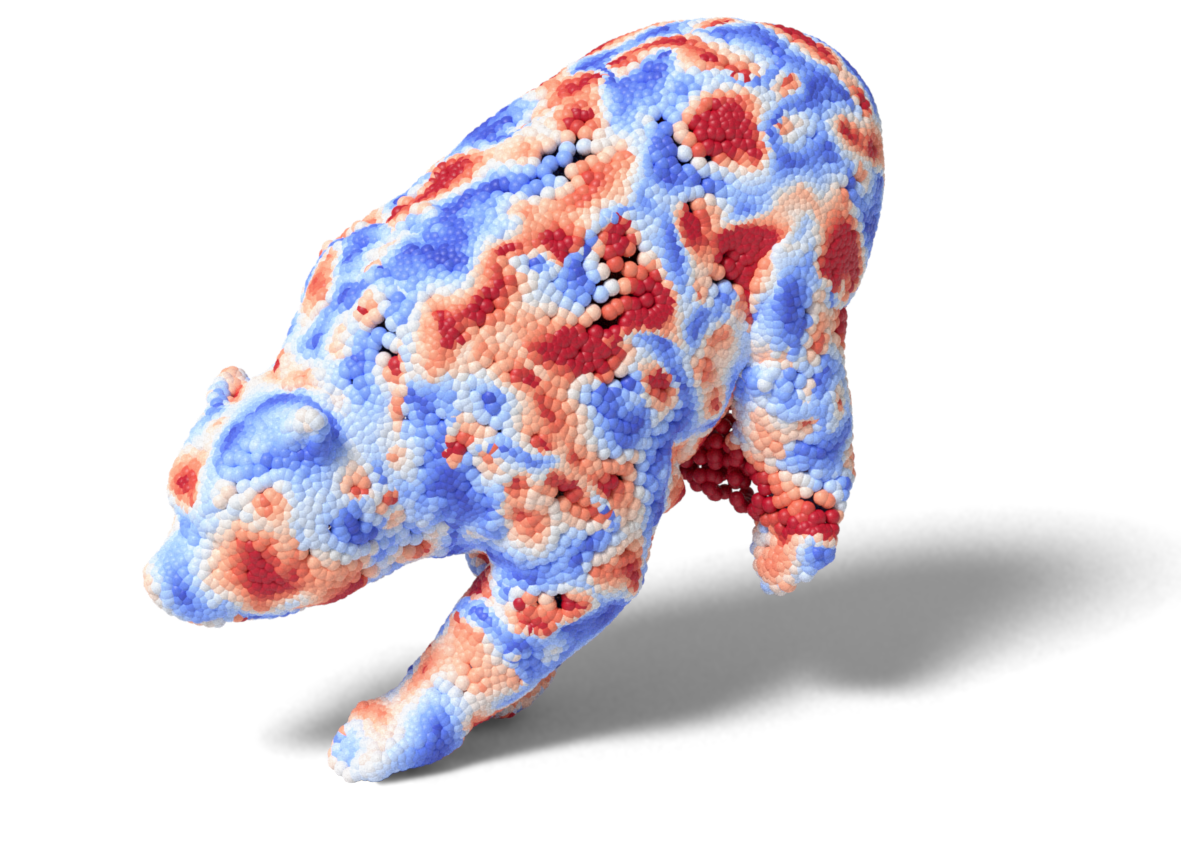}};
    \node[anchor=north west, inner sep=0] at (10.80,0.00) {\includegraphics[width=1.70cm]{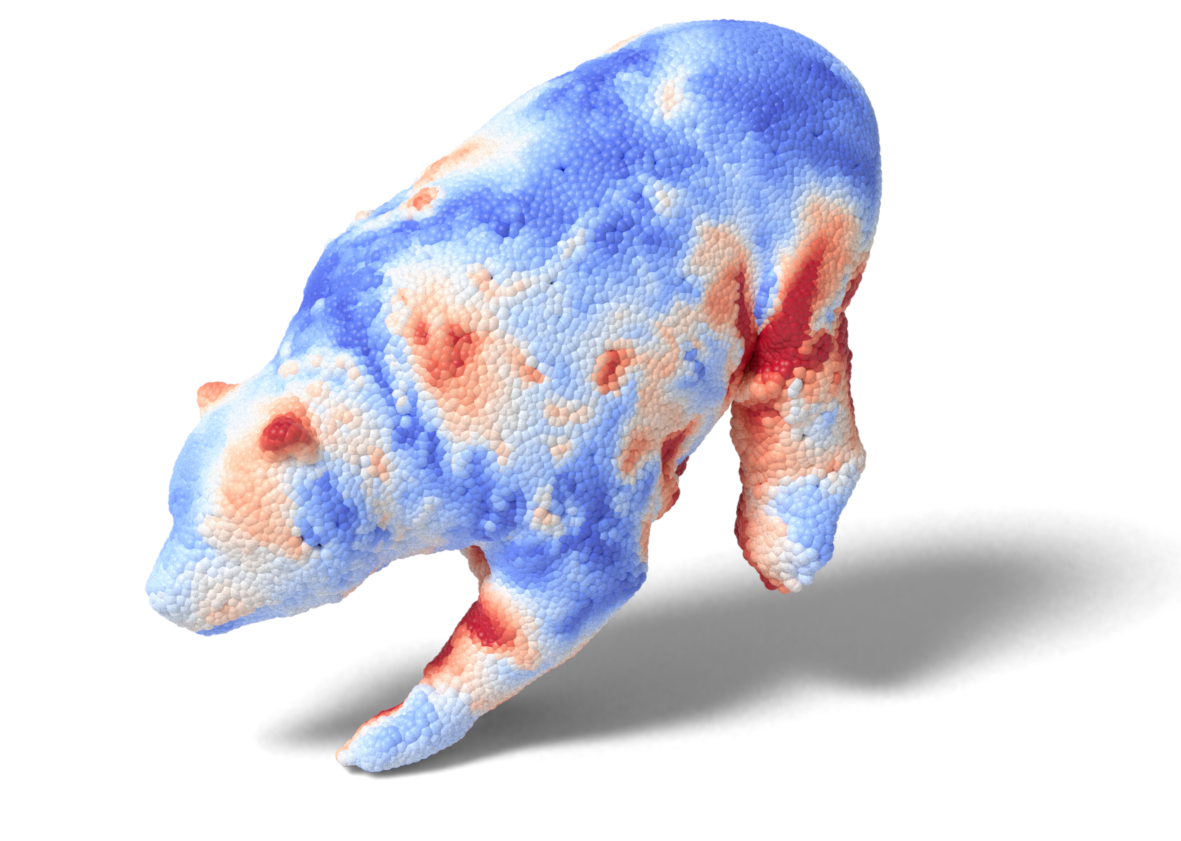}};
    \node[anchor=north west, inner sep=0] at (12.56,0.00) {\includegraphics[width=1.70cm]{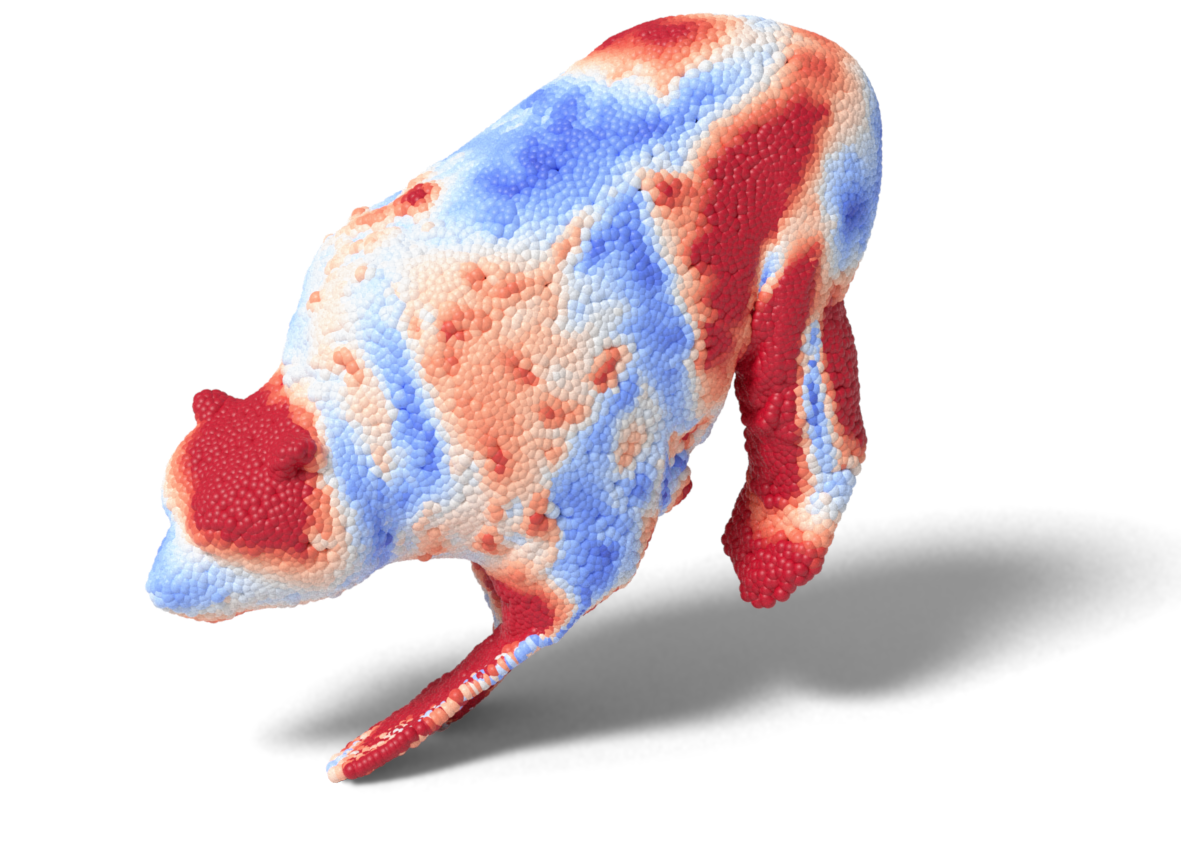}};
    \node[anchor=north west, inner sep=0] at (14.32,0.00) {\includegraphics[width=1.70cm]{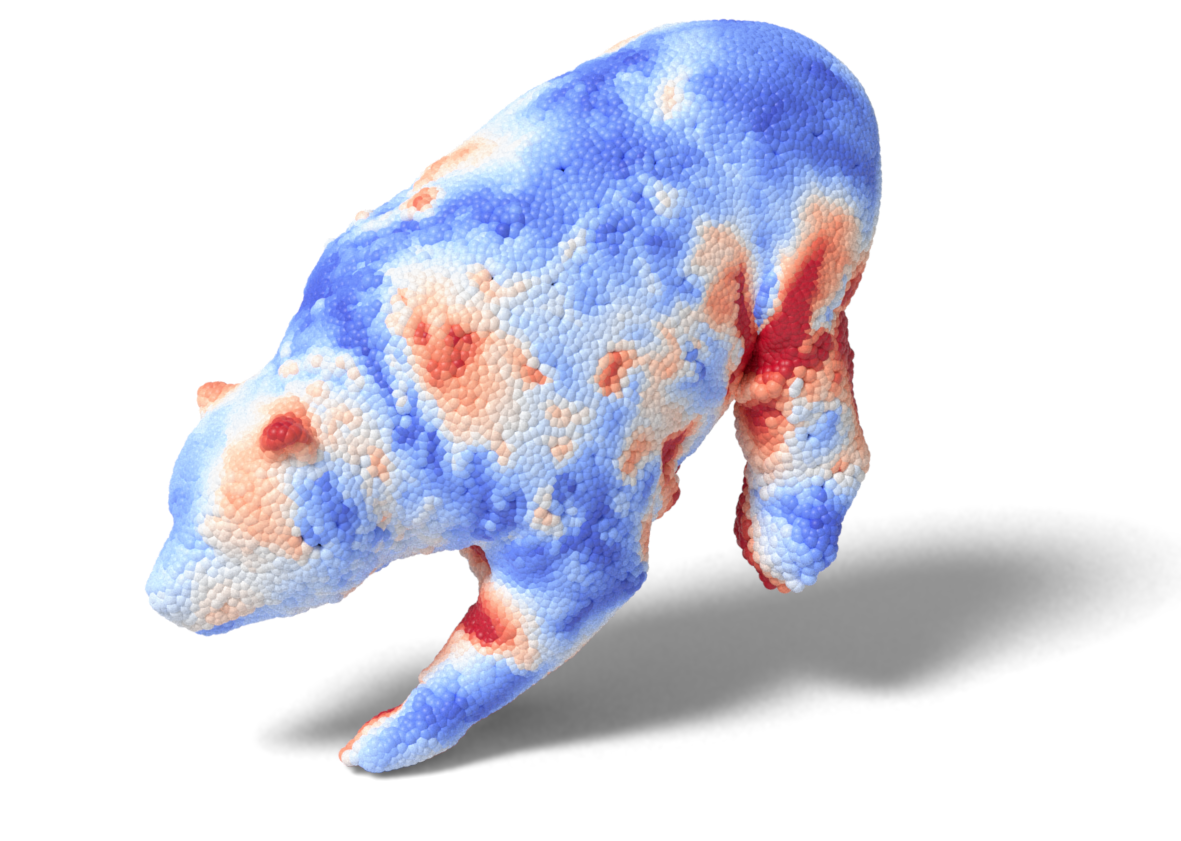}};

    \node[anchor=north, align=center, inner sep=0, font=\scriptsize] at (2.61,-1.29) {$t{=}34$};
    \node[anchor=north, align=center, inner sep=0, font=\scriptsize] at (4.61,-1.29) {\textbf{1.68}};
    \node[anchor=north, align=center, inner sep=0, font=\scriptsize] at (6.37,-1.29) {2.37};
    \node[anchor=north, align=center, inner sep=0, font=\scriptsize] at (8.13,-1.29) {3.53};
    \node[anchor=north, align=center, inner sep=0, font=\scriptsize] at (9.89,-1.29) {3.39};
    \node[anchor=north, align=center, inner sep=0, font=\scriptsize] at (11.65,-1.29) {3.32};
    \node[anchor=north, align=center, inner sep=0, font=\scriptsize] at (13.41,-1.29) {4.86};
    \node[anchor=north, align=center, inner sep=0, font=\scriptsize] at (15.17,-1.29) {3.25};

    \node[anchor=north west, inner sep=0] at (0.00,-1.85) {\includegraphics[width=1.70cm]{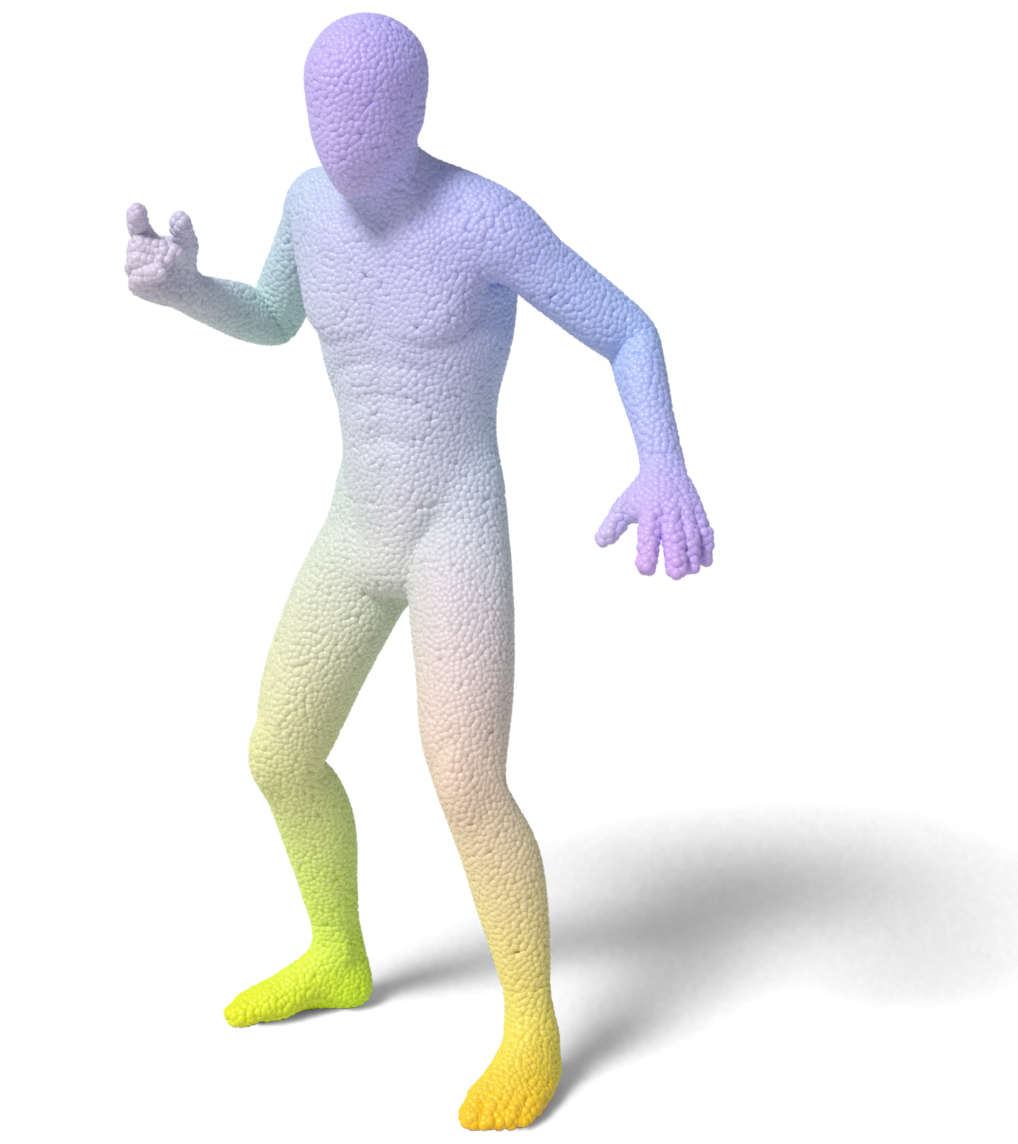}};
    \node[anchor=north west, inner sep=0] at (1.76,-1.85) {\includegraphics[width=1.70cm]{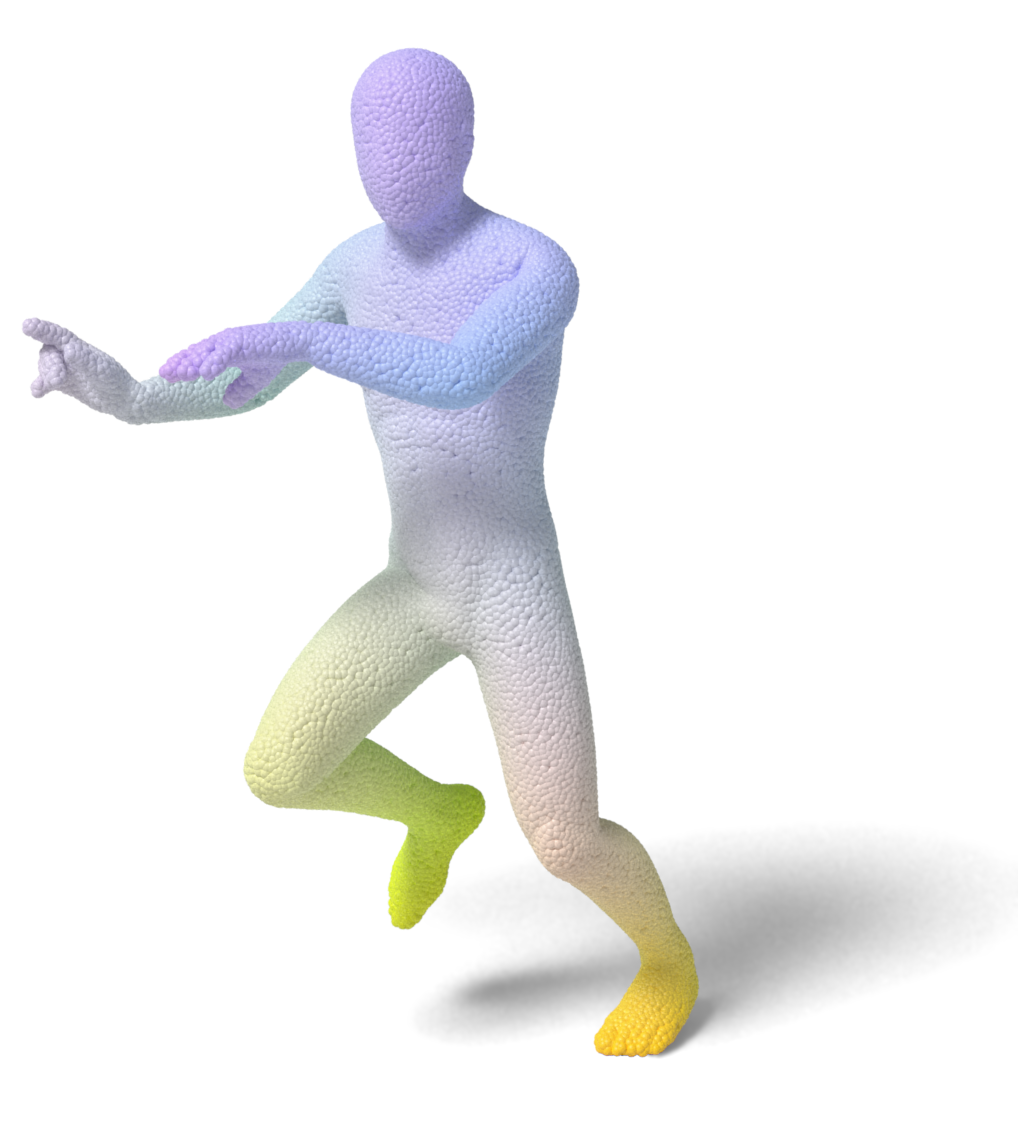}};
    \node[anchor=north west, inner sep=0] at (3.76,-1.85) {\includegraphics[width=1.70cm]{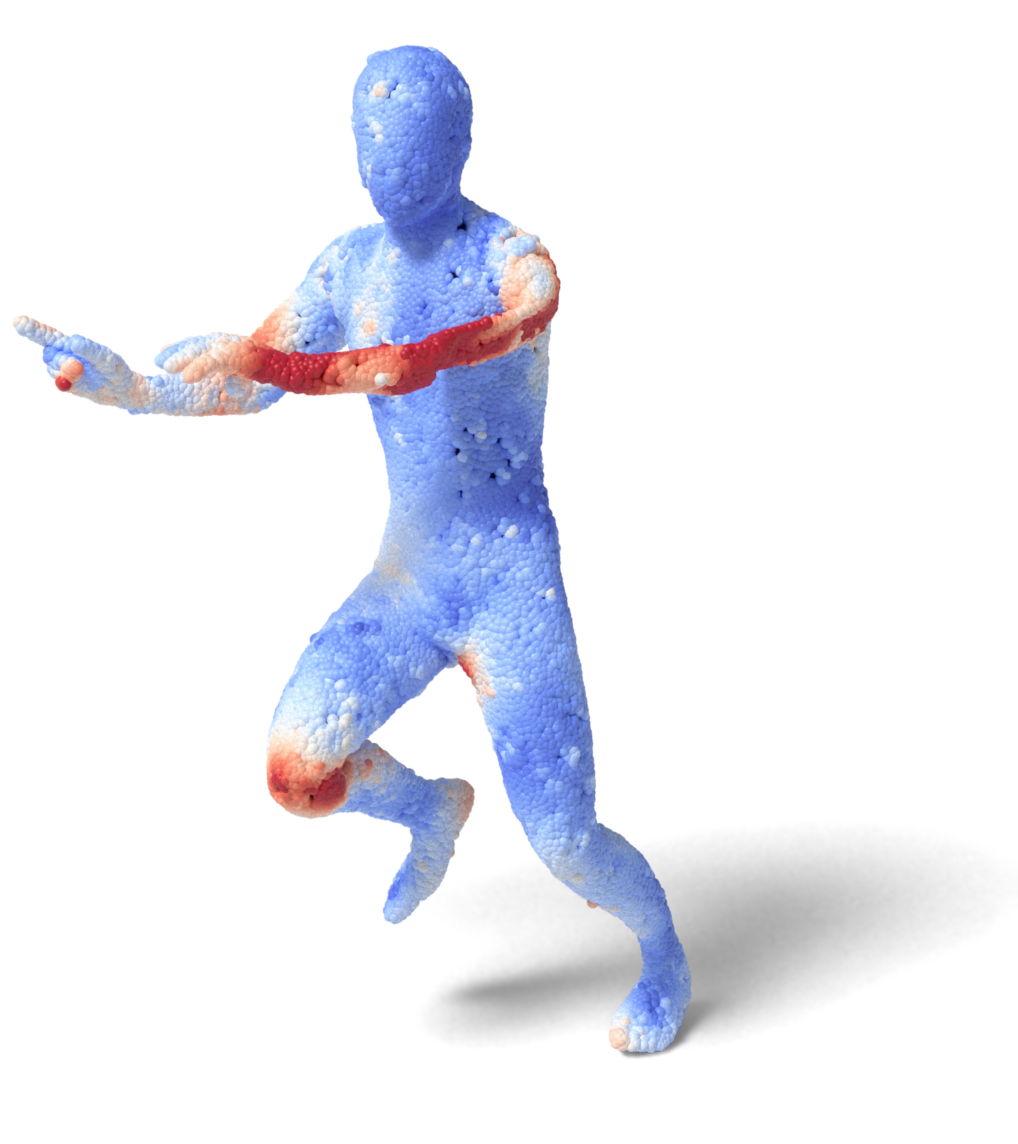}};
    \node[anchor=north west, inner sep=0] at (5.52,-1.85) {\includegraphics[width=1.70cm]{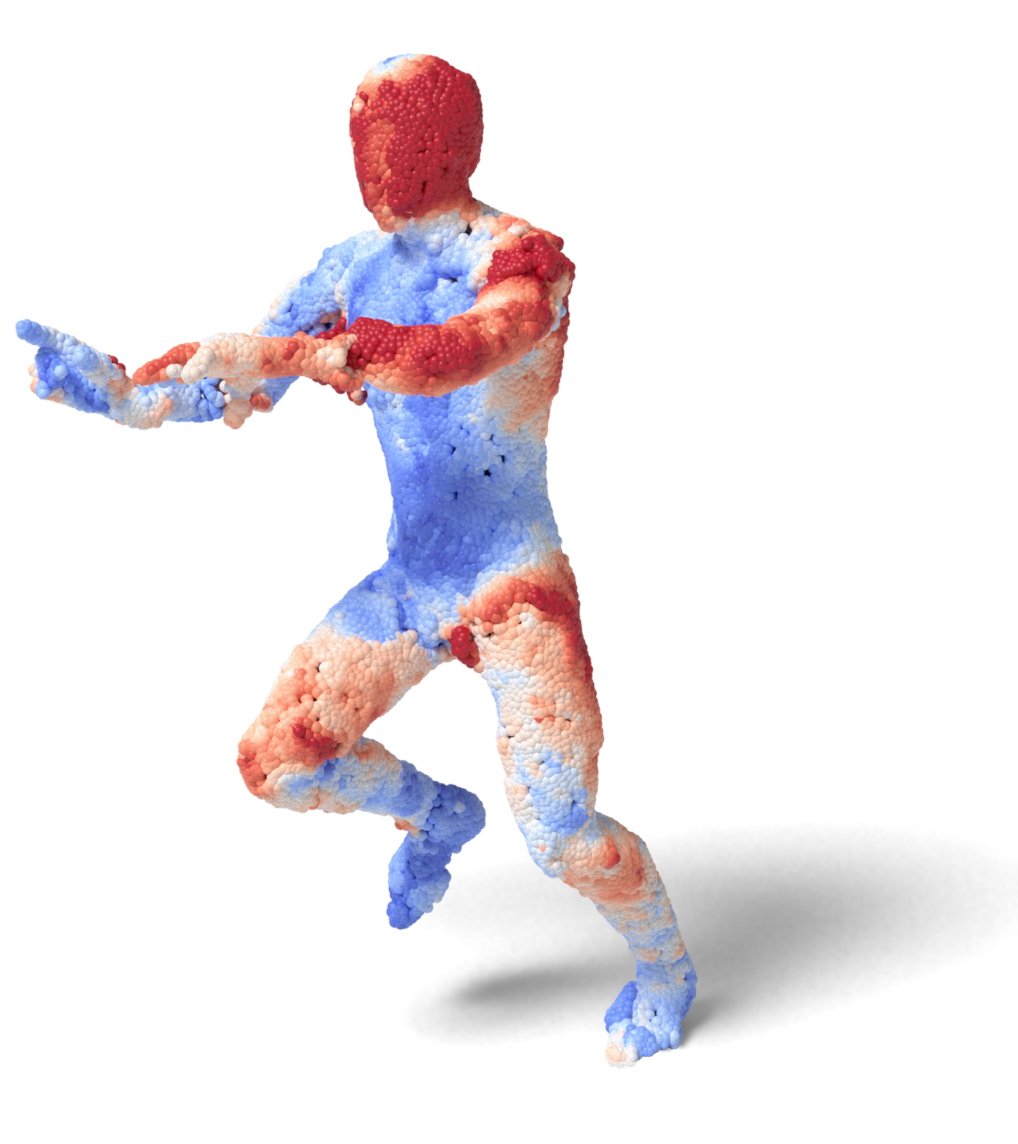}};
    \node[anchor=north west, inner sep=0] at (7.28,-1.85) {\includegraphics[width=1.70cm]{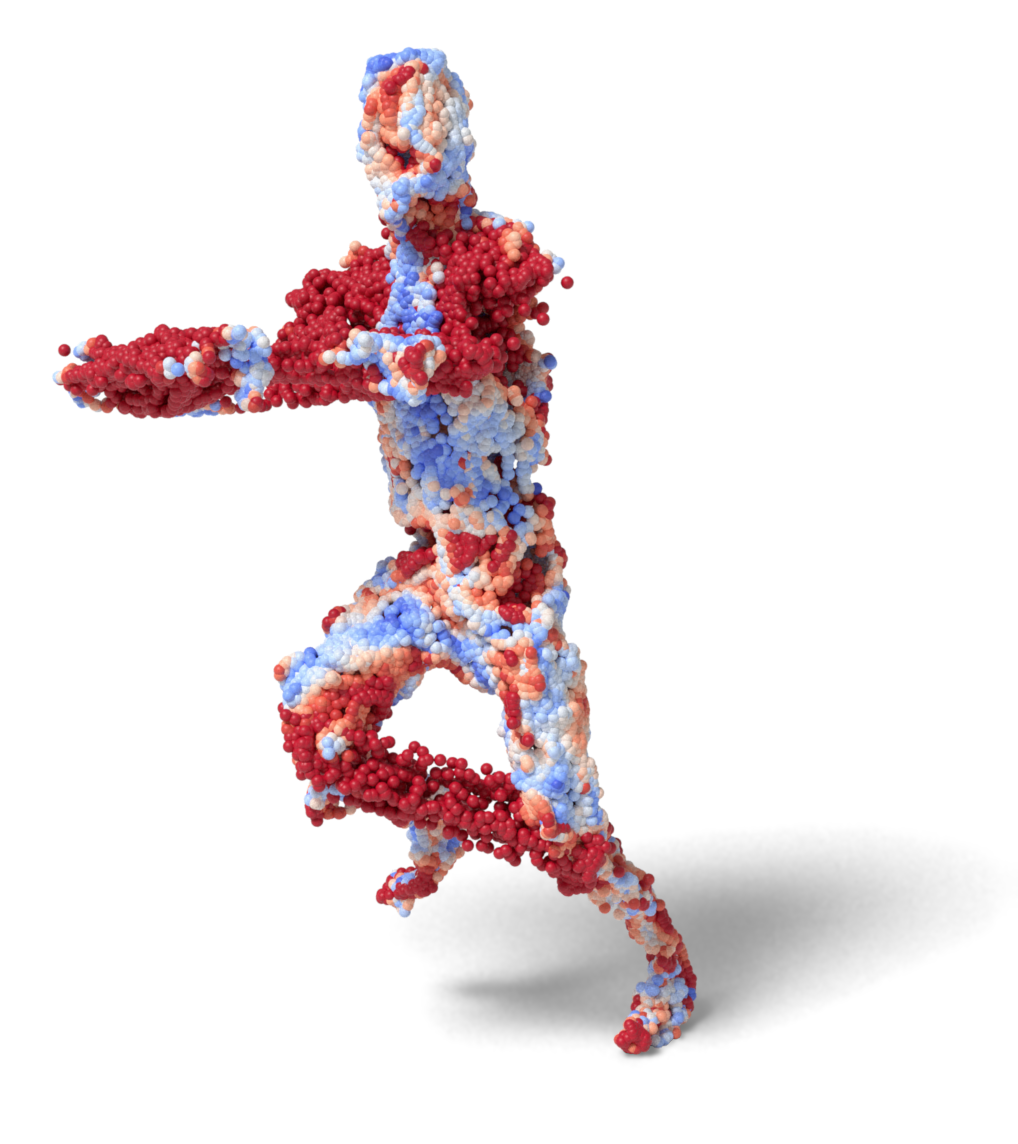}};
    \node[anchor=north west, inner sep=0] at (9.04,-1.85) {\includegraphics[width=1.70cm]{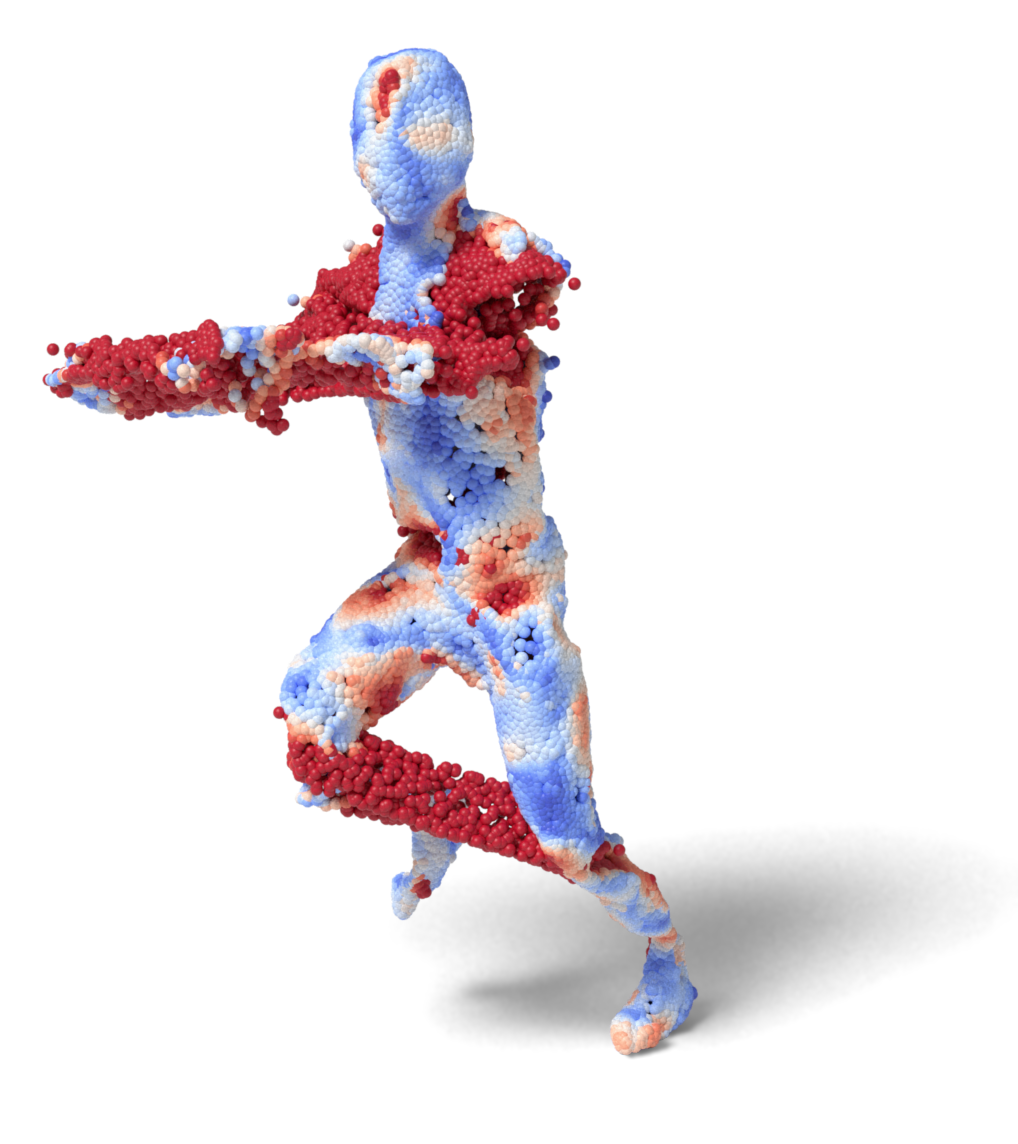}};
    \node[anchor=north west, inner sep=0] at (10.80,-1.85) {\includegraphics[width=1.70cm]{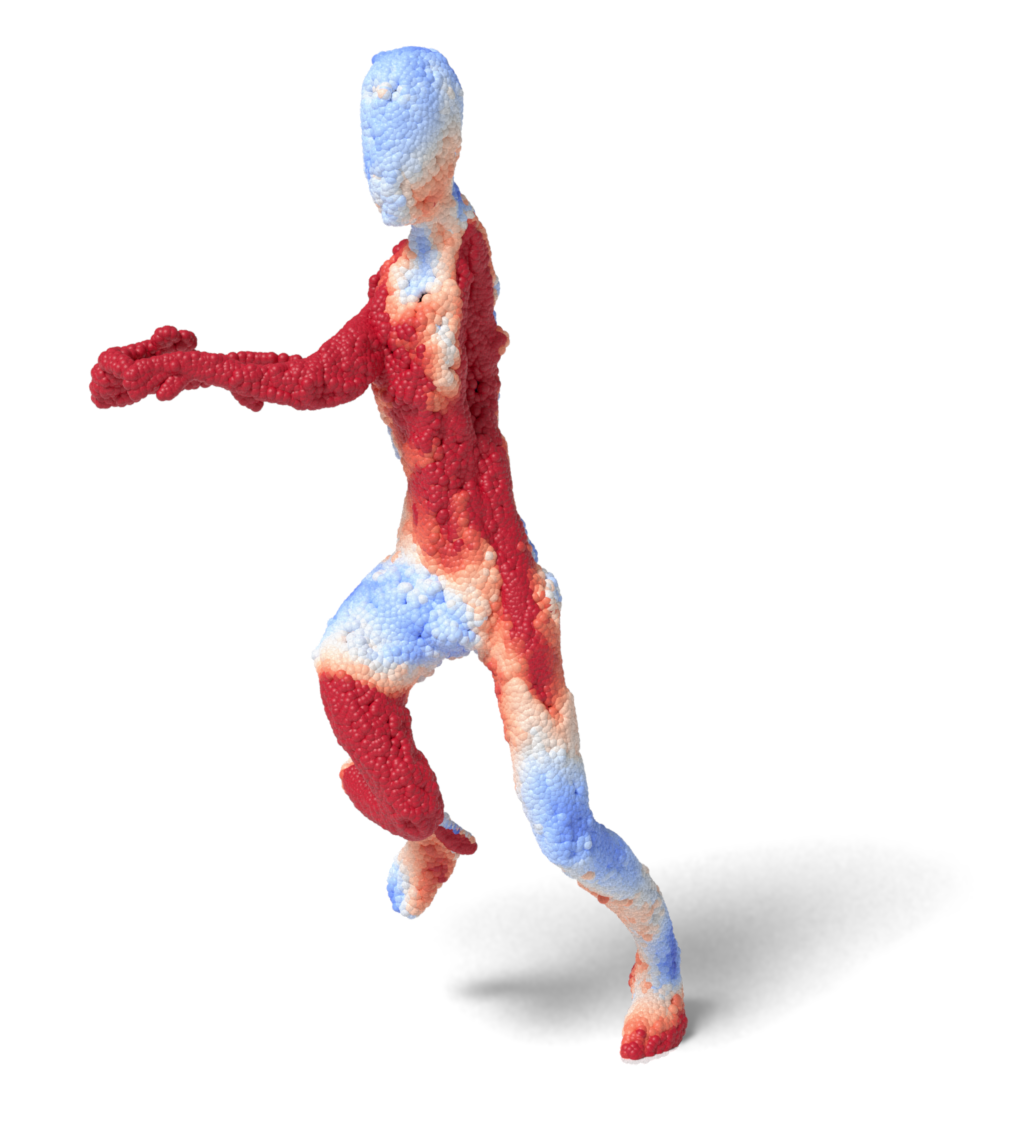}};
    \node[anchor=north west, inner sep=0] at (12.56,-1.85) {\includegraphics[width=1.70cm]{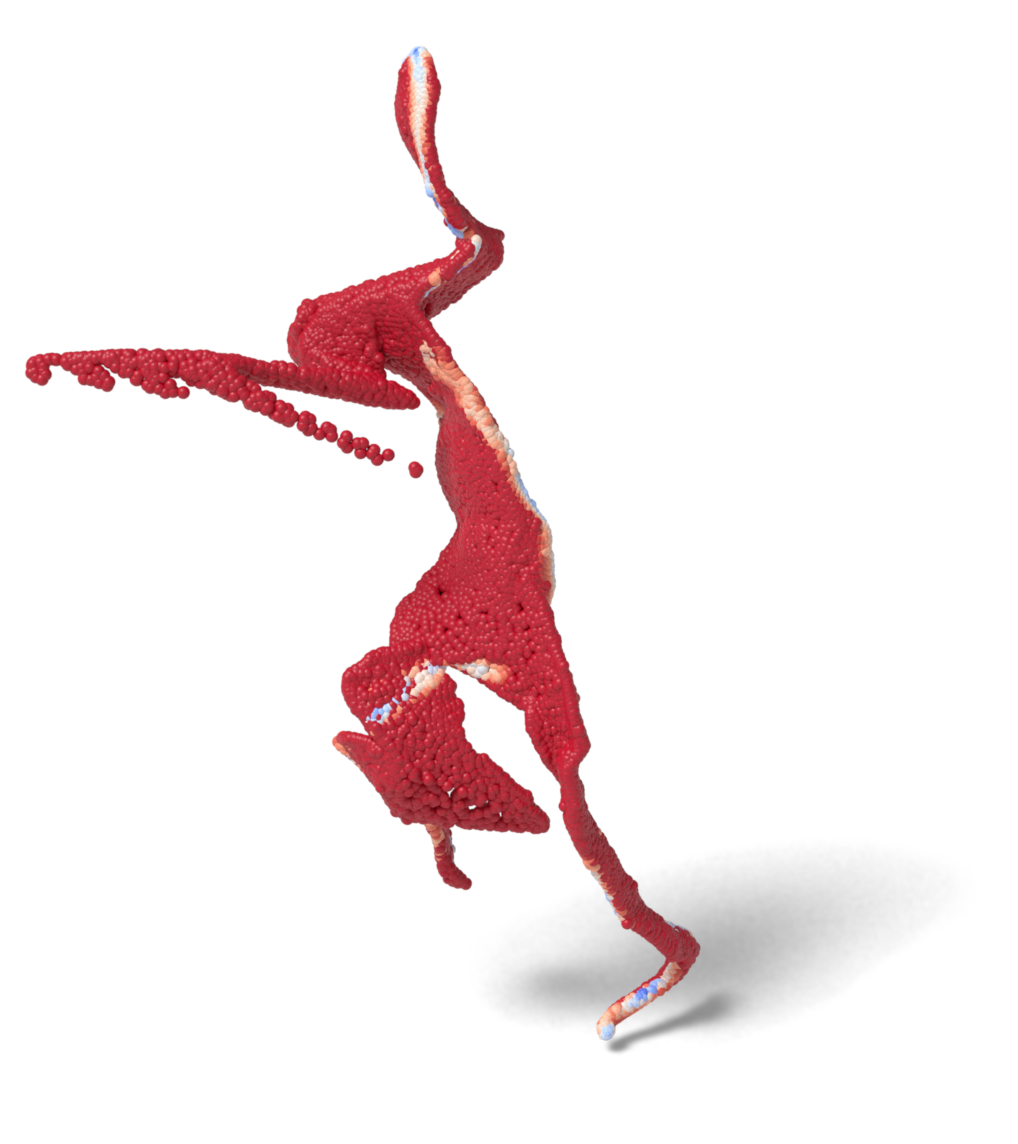}};
    \node[anchor=north west, inner sep=0] at (14.32,-1.85) {\includegraphics[width=1.70cm]{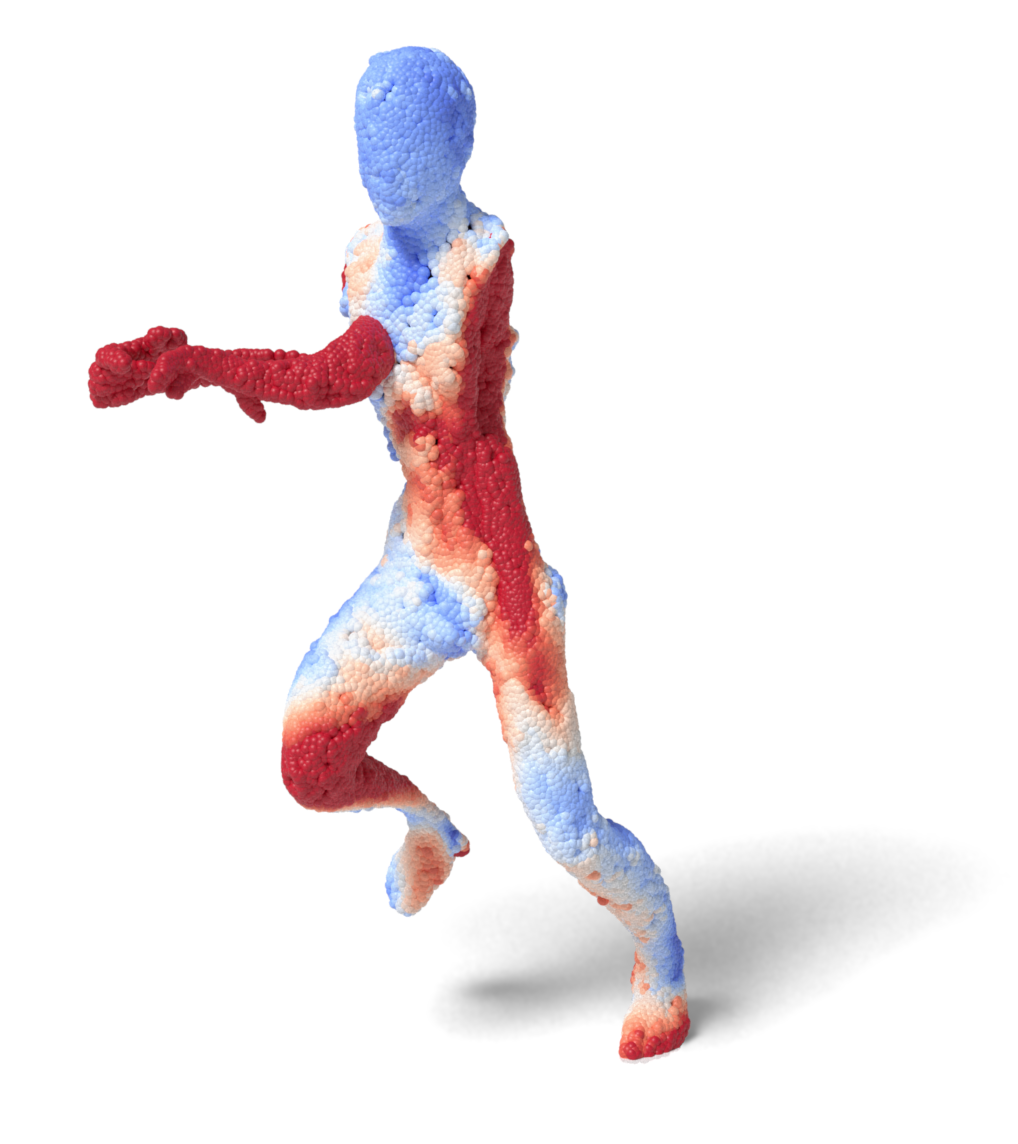}};

    \node[anchor=west, inner sep=0] at (16.17,-2.0) {\includegraphics[height=3.5cm]{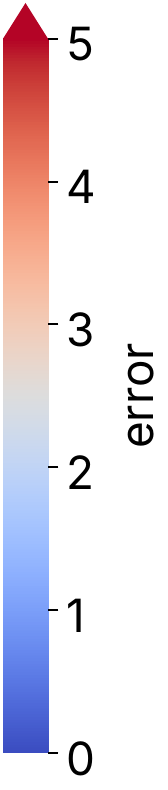}};

    \node[anchor=north, align=center, inner sep=0, font=\scriptsize] at (2.61,-3.84) {$t{=}44$};
    \node[anchor=north, align=center, inner sep=0, font=\scriptsize] at (4.61,-3.84) {\textbf{1.89}};
    \node[anchor=north, align=center, inner sep=0, font=\scriptsize] at (6.37,-3.84) {2.81};
    \node[anchor=north, align=center, inner sep=0, font=\scriptsize] at (8.13,-3.84) {8.69};
    \node[anchor=north, align=center, inner sep=0, font=\scriptsize] at (9.89,-3.84) {7.96};
    \node[anchor=north, align=center, inner sep=0, font=\scriptsize] at (11.65,-3.84) {8.20};
    \node[anchor=north, align=center, inner sep=0, font=\scriptsize] at (13.41,-3.84) {11.71};
    \node[anchor=north, align=center, inner sep=0, font=\scriptsize] at (15.17,-3.84) {6.30};

    \node[anchor=north, align=center, inner sep=0, font=\footnotesize] at (0.85,-4.15) {Source};
    \node[anchor=north, align=center, inner sep=0, font=\footnotesize] at (2.61,-4.15) {Target};
    \node[anchor=north, align=center, inner sep=0, font=\footnotesize] at (4.61,-4.15) {\textbf{Ours}};
    \node[anchor=north, align=center, inner sep=0, font=\footnotesize] at (6.37,-4.15) {ERNet};
    \node[anchor=north, align=center, inner sep=0, font=\footnotesize] at (8.13,-4.15) {IDW};
    \node[anchor=north, align=center, inner sep=0, font=\footnotesize] at (9.89,-4.15) {RBF};
    \node[anchor=north, align=center, inner sep=0, font=\footnotesize] at (11.65,-4.15) {NICP};
    \node[anchor=north, align=center, inner sep=0, font=\footnotesize] at (13.41,-4.15) {NDP};
    \node[anchor=north, align=center, inner sep=0, font=\footnotesize] at (15.17,-4.15) {GraphSCNet};

    \draw[gray] (3.61,0.00) -- (3.61,-4.45);
  \end{tikzpicture}%
  }
  \caption{Qualitative comparison on DT4D-A \textit{(top)} and DT4D-H \textit{(bottom)}. All methods use Lepard correspondences, except ERNet. Colors indicate per-point error to the target on a shared scale; numbers denote the mean error ($\times10^{-2}$).}
  \label{fig:qualitative_comparison}
\end{figure*}

\begin{figure}[!htbp]
  \centering
  \resizebox{\columnwidth}{!}{%
  \begin{tikzpicture}
    \node[anchor=north west, inner sep=0] at (0.00,0) {\includegraphics[height=4.0cm]{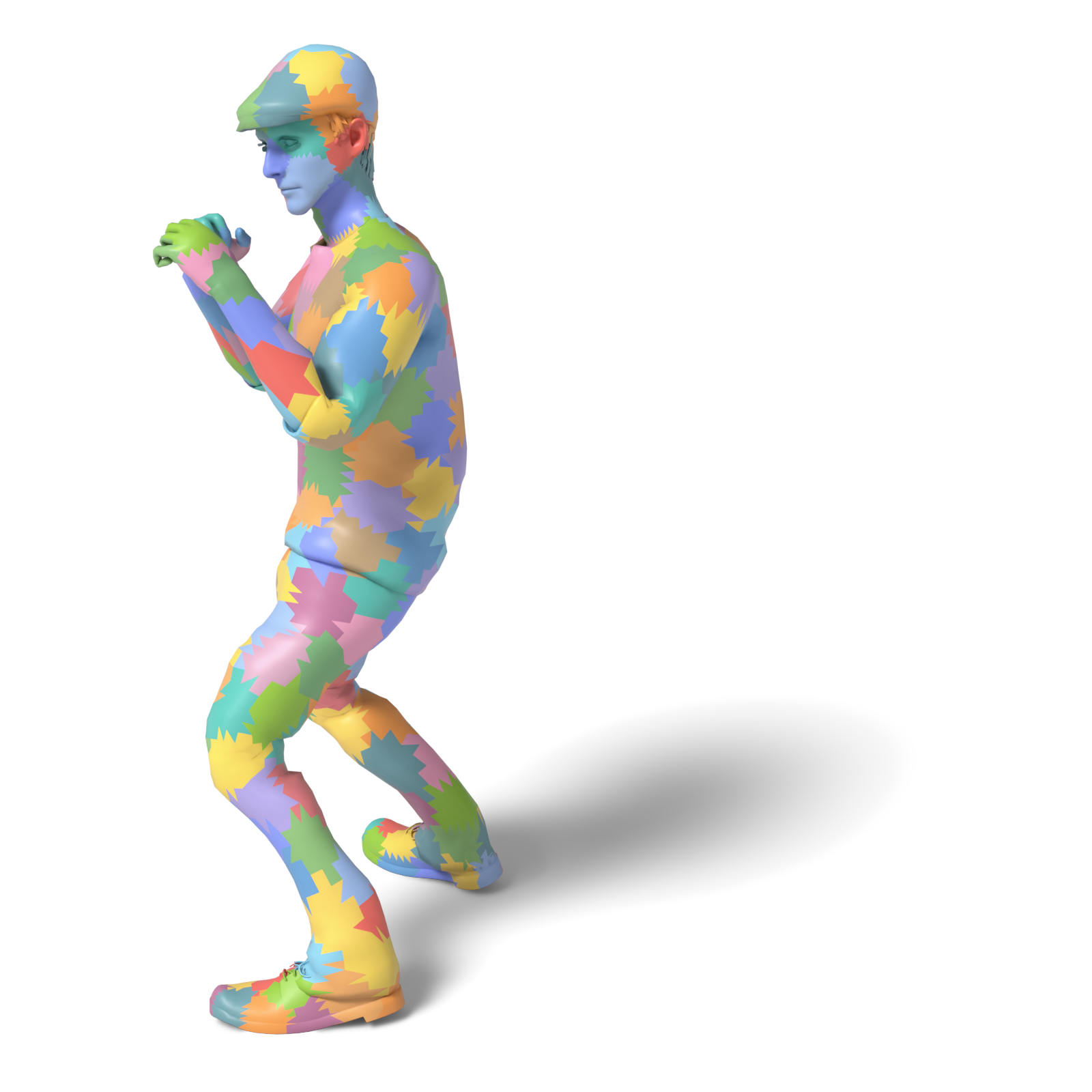}};

    \node[anchor=north west, inner sep=0] at (3.40,0) {\includegraphics[height=4.0cm]{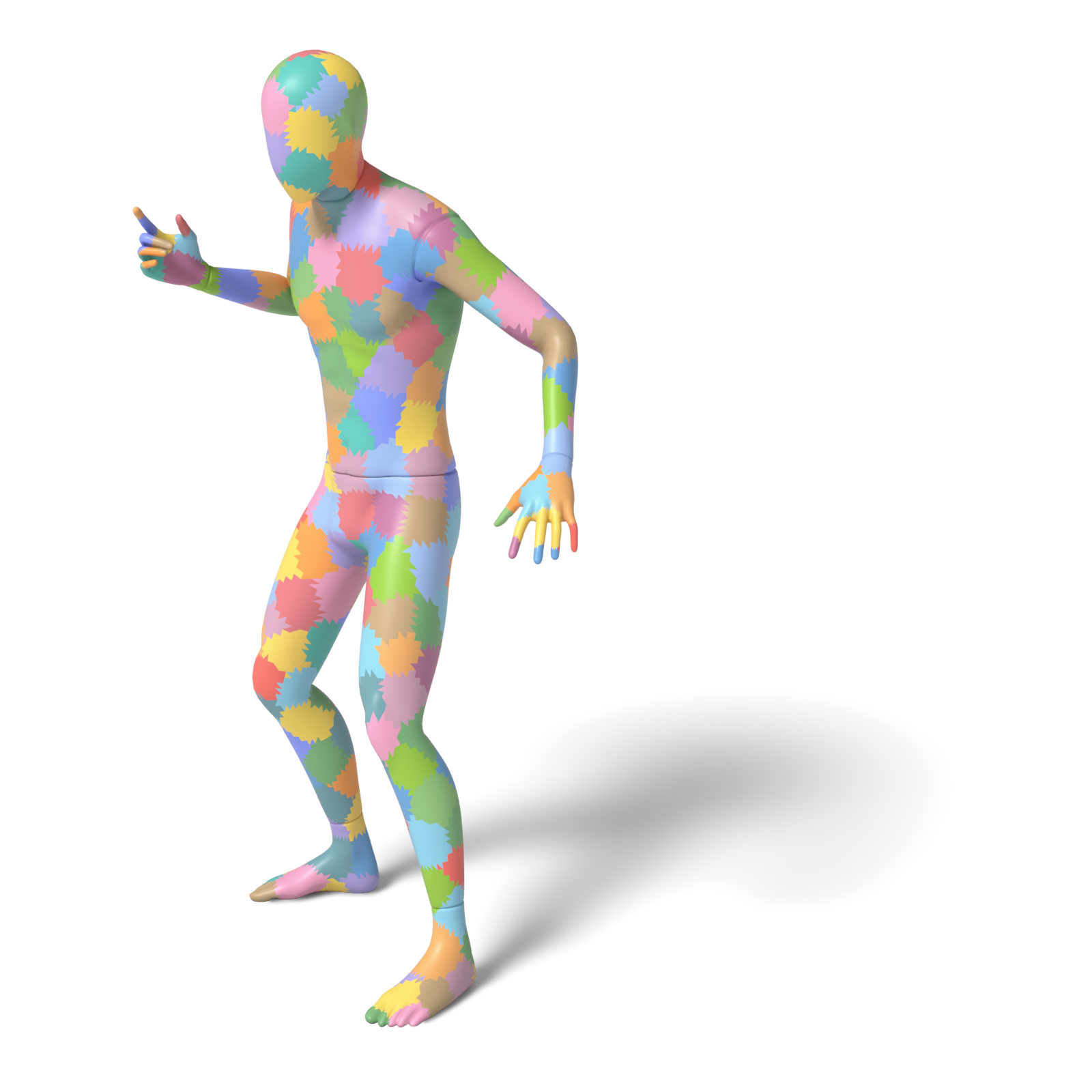}};

    \node[anchor=north west, inner sep=0] at (7.07,0) {\includegraphics[height=4.0cm]{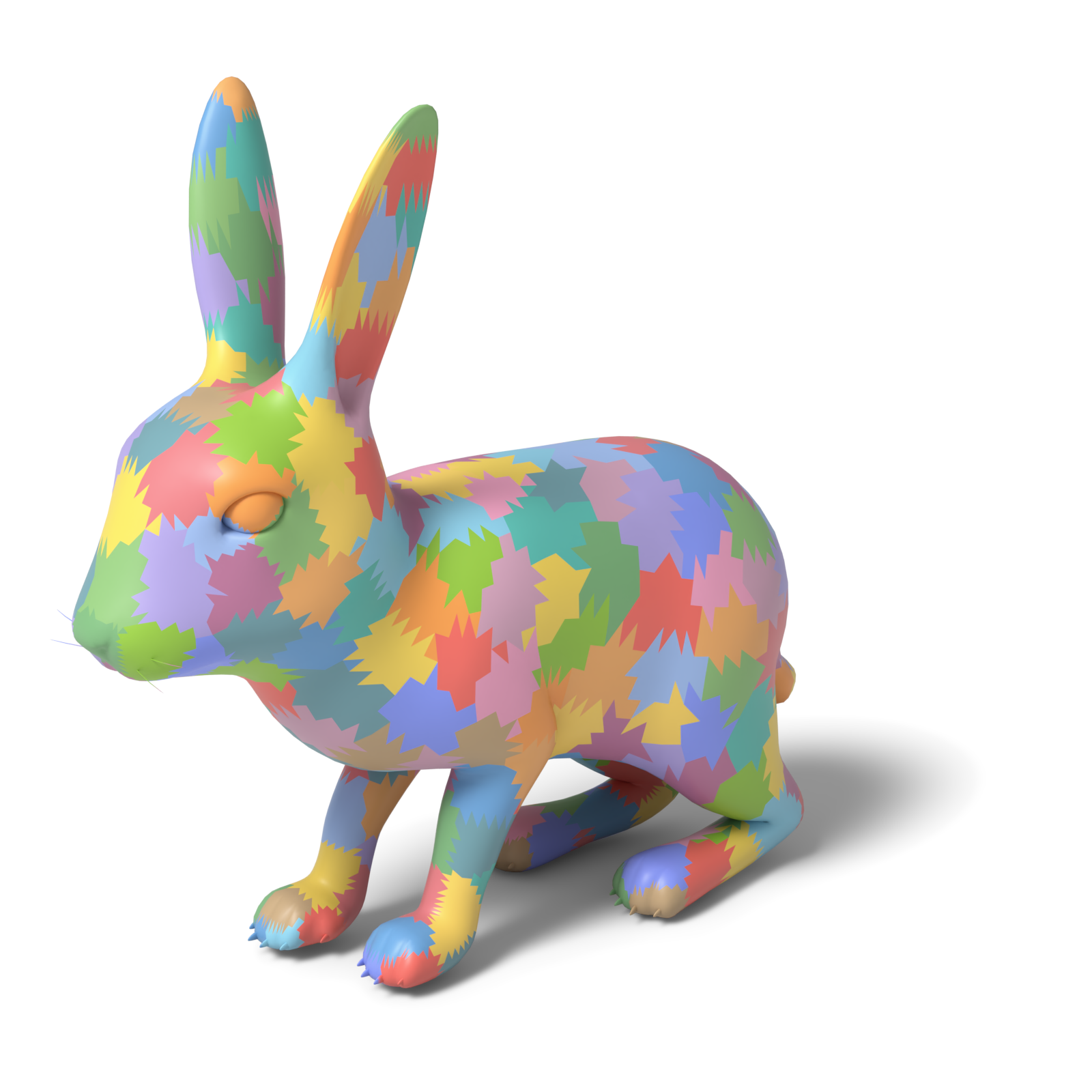}};

    \node[anchor=north west, inner sep=0] at (11.43,0) {\includegraphics[height=4.0cm]{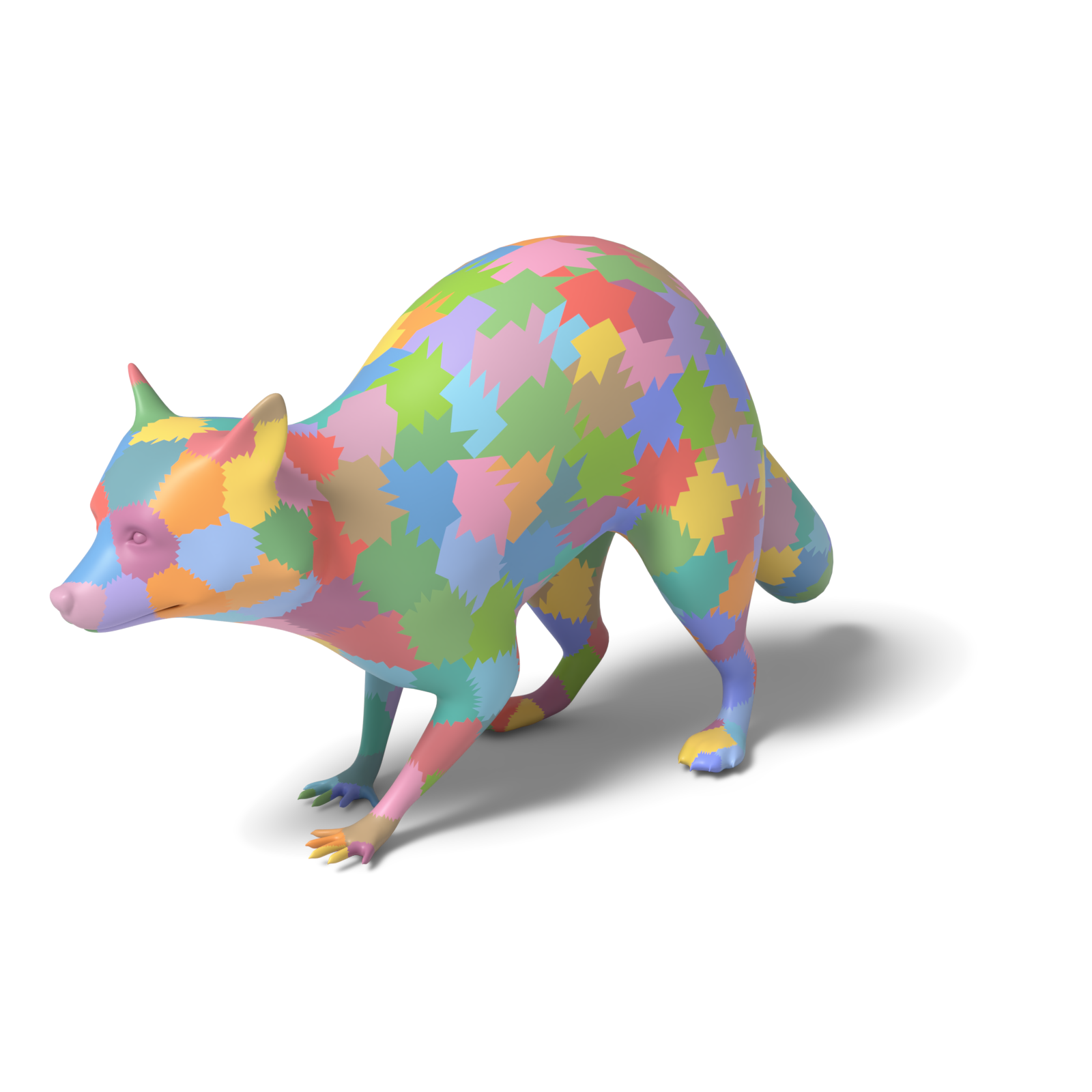}};
  \end{tikzpicture}%
  }
  \caption{Visualization of the HKS-guided soft geometric partitions on representative DT4D-H and DT4D-A source point clouds.}
  \label{fig:partitions}
\end{figure}

\begin{table}[!htbp]
\centering
\caption{Generalization on CAPE. Metrics: ATE ($\times 10^{-2}$, $\downarrow$) and $\delta_{0.01}/\delta_{0.05}$ ($\%$, $\uparrow$). Results in normalized coordinates. \textbf{Bold}: best overall; \underline{underlined}: best per correspondence type.}
\label{tab:generalization_cape}
\footnotesize
\renewcommand{\arraystretch}{0.88}
\setlength{\tabcolsep}{3.5pt}
\begin{tabular}{ll|ccc}
\toprule
\multicolumn{2}{l|}{\textbf{Method}} & ATE$_{\downarrow}$ & $\delta_{0.01{\uparrow}}$ & $\delta_{0.05{\uparrow}}$ \\
\midrule
\multirow{6}{*}{\rotatebox[origin=c]{90}{\textit{GeoTrans. \cite{qin2023geotransformer}}}} 
& + IDW \cite{shepard1968two}     & 7.88 & 30.32 & 70.96 \\
& + RBF \cite{de2007mesh}         & 7.83 & 31.44 & 70.68 \\
& + NICP \cite{amberg2007optimal} & 8.58 & 13.97 & 65.82 \\
& + NDP \cite{li2022non}          & 8.06 & 16.33 & 68.26 \\
& + GraphSCNet \cite{qin2023deep} & 8.27 & 17.13 & 68.38 \\
& \textbf{+ 4D-FAR (Ours)}        & \underline{7.82} & \underline{37.05} & \underline{72.42} \\
\midrule
\multirow{6}{*}{\rotatebox[origin=c]{90}{\textit{Lepard \cite{li2022lepard}}}} 
& + IDW \cite{shepard1968two}     & 6.47 & 40.40 & 75.42 \\
& + RBF \cite{de2007mesh}         & 6.55 & 39.50 & 75.70 \\
& + NICP \cite{amberg2007optimal} & 6.36 & 31.60 & 72.11 \\
& + NDP \cite{li2022non}          & 9.26 & 16.69 & 58.48 \\
& + GraphSCNet \cite{qin2023deep} & \textbf{4.94} & 44.07 & 82.39 \\
& \textbf{+ 4D-FAR (Ours)}        & 4.98 & \textbf{50.84} & \textbf{84.34} \\
\midrule
\multirow{4}{*}{\rotatebox[origin=c]{90}{\textit{Standalone}}}
& NICP~\cite{amberg2007optimal}   & 9.34 & 39.51 & 70.19 \\
& NDP~\cite{li2022non}            & 9.36 & 35.78 & 69.14 \\
& NSFP~\cite{li2021neural}        & 9.95 & 19.51 & 58.06 \\
& ERNet~\cite{he2025ernet}        & 8.46 & 31.50 & 77.57 \\
\bottomrule
\end{tabular}
\end{table}

\autoref{tab:results_dt4d_a} and \autoref{tab:results_dt4d_h} report quantitative registration performance on DT4D-A and DT4D-H under varying noise levels and $50\%$ occlusion, while \autoref{fig:qualitative_comparison} provides corresponding qualitative comparisons on representative sequences. Additionally, \autoref{fig:partitions} illustrates the learned HKS-guided soft partitions on the source geometry. \autoref{tab:generalization_cape} reports the generalization results on the CAPE dataset.

\paragraph{Ablation Study.}
\begin{table}[!htbp]
\centering
\caption{Ablation on clean DT4D-H and Lepard correspondences. Metrics: ATE ($\times 10^{-2}$, $\downarrow$), $\delta_{0.01}/\delta_{0.05}$ ($\%$, $\uparrow$), and $E_{\text{acc}}$ ($\times 10^{-2}$, $\downarrow$). $^*p < 0.05$ (paired Wilcoxon test vs. \textbf{Ours}).}
\label{tab:ablation_dt4d_h}
\footnotesize
\renewcommand{\arraystretch}{0.85}
\setlength{\tabcolsep}{4pt}
\begin{tabular}{l|cccc}
\toprule
\textbf{Configuration} & ATE$_{\downarrow}$ & $\delta_{0.01{\uparrow}}$ & $\delta_{0.05{\uparrow}}$ & $E_{\text{acc}\downarrow}$ \\
\midrule
\multicolumn{5}{l}{\textit{(i) Architectural Components}} \\
w/o Spatial Attention             & 3.48$^*$ & 55.45$^*$ & 92.44$^*$ & 1.42$^*$ \\
w/o Temporal Attention            & 2.82$^*$ & 65.25$^*$ & 93.99$^*$ & 1.96$^*$ \\
w/o Frame Averaging               & 3.00$^*$ & 63.81$^*$ & 93.78$^*$ & 1.36$^*$ \\
w/o Frame Averaging + $SE(3)$ Aug   & 2.88$^*$ & 66.76$^*$ & 94.52$^*$ & 1.29$^*$ \\
\textbf{Full Model (Ours)}        & \textbf{2.45} & \textbf{72.74} & \textbf{95.30} & \textbf{0.97} \\
\midrule
\multicolumn{5}{l}{\textit{(ii) Spatial Moment Aggregation Order}} \\
Moment Order 0 Only ($\mu^{(0)}$)       & 2.73$^*$ & 65.85$^*$ & 94.89$^*$ & 1.05$^*$ \\
\textbf{Up to 1st-Order (Ours)}         & 2.45 & 72.74 & \textbf{95.30} & \textbf{0.97} \\
Up to 2nd-Order ($\mu^{(0..2)}$)        & \textbf{2.42} & \textbf{72.78} & 95.23 & \textbf{0.97} \\
\midrule
\multicolumn{5}{l}{\textit{(iii) HKS Spectral Bias ($\alpha$)}} \\
$\alpha = 0.0$ (Euclidean FPS)           & 2.54$^*$ & 72.20$^*$ & 94.93$^*$ & 1.02$^*$ \\
\textbf{$\mathbf{\alpha = 0.3}$ (Ours)} & \textbf{2.45} & \textbf{72.74} & \textbf{95.30} & \textbf{0.97} \\
$\alpha = 0.5$                          & 3.72$^*$ & 51.97$^*$ & 91.44$^*$ & 2.24$^*$ \\
\midrule
\multicolumn{5}{l}{\textit{(iv) Number of Soft Partitions ($S$)}} \\
$S = 32$                                & 4.03$^*$ & 47.11$^*$ & 89.92$^*$ & 1.71$^*$ \\
$S = 64$                                & 3.32$^*$ & 56.63$^*$ & 92.27$^*$ & 1.41$^*$ \\
$S = 128$                               & 2.74$^*$ & 68.09$^*$ & 94.45$^*$ & 1.08$^*$ \\
$\mathbf{S = 256}$ (\textbf{Ours})      & \textbf{2.45} & \textbf{72.74} & \textbf{95.30} & \textbf{0.97} \\
\bottomrule
\end{tabular}
\end{table}
\autoref{tab:ablation_dt4d_h} reports ablations on DT4D-H evaluated per sequence via paired Wilcoxon signed-rank tests ($p < 0.05$). To quantify temporal smoothness, we also measure the acceleration error ($E_{\text{acc}}$), computed as the mean $L_2$ norm of discrete second-order temporal differences. We ablate four key aspects:
(i) \textit{Architectural components} validate the necessity of spatial attention, temporal attention, and frame averaging. 
(ii) \textit{Moment aggregation order} shows that zero-order pooling is insufficient, while second-order moments yield no significant improvement over our first-order formulation. 
(iii) \textit{HKS spectral bias} demonstrates that $\alpha=0.3$ is optimal for geometry-aware centroid sampling compared to standard Euclidean FPS ($\alpha=0$). 
(iv) \textit{Number of soft partitions} decreasing the number of partitions $S$ shows a decrease in performance.
\section{Discussion}

We discuss 4D-FAR in relation to the four requirements for practical 4D non-rigid registration introduced in \autoref{sec:intro}, and then summarize its limitations.

\paragraph{Registration Accuracy.}
On the clean DT4D-A and DT4D-H benchmarks, 4D-FAR achieves the best results across almost all reported metrics. This consistent performance across both coarse and fine accuracy thresholds indicates that 4D-FAR captures the overall deformation while better preserving local detail. On CAPE, 4D-FAR achieves the highest \(\delta_{0.01}\) and \(\delta_{0.05}\) among correspondence-based methods with either GeoTransformer or Lepard, and outperforms standalone baselines overall.

\paragraph{Robustness to Noise and Partial Observations.}
Both correspondence extractors become less reliable as target noise and occlusion increase (\autoref{sec:corr_quality}). On DT4D-H, 4D-FAR outperforms methods using the same extractor across all tested conditions and standalone baselines on most metrics. On DT4D-A, 4D-FAR achieves the best results on most metrics, both overall and within each extractor group. However, performance still depends on correspondence quality. On DT4D-A, with GeoTransformer correspondences at \(\sigma = 0.03\), 4D-FAR improves most metrics over methods using the same inputs, but remains substantially less accurate than with clean correspondences. This indicates that space-time refinement can propagate residual motion cues, but cannot fully compensate for heavily corrupted correspondences.

\paragraph{Computational Efficiency.}
4D-FAR replaces costly test-time optimization with a feed-forward dense-field decoder, while computing source partitions offline. The decoder introduces only a modest runtime overhead, $23$ ms with Lepard and $32$ ms with GeoTransformer, making dense deformation estimation from sparse correspondences computationally efficient. Although the upstream matcher ultimately bounds end-to-end throughput, 4D-FAR's modularity enables selecting the most suitable correspondence extractor based on the problem's specific constraints.

\paragraph{\texorpdfstring{$\bm{SE(3)}$-Equivariance}{SE(3)-Equivariance}.} 
As shown in \autoref{tab:results_dt4d_a} and \autoref{tab:results_dt4d_h}, 4D-FAR achieves $SE(3)$-equivariance within the PCA canonical frame, leading to measurable accuracy gains (\autoref{tab:ablation_dt4d_h}). In contrast, learning-based competing methods only pursue equivariance via $SE(3)$ data augmentation, which forces the network to waste representational capacity on learning rigid transformations. As demonstrated in our ablation study (\autoref{tab:ablation_dt4d_h}), replacing frame averaging with $SE(3)$ data augmentation reduces registration accuracy.


\textbf{Limitations.} Although 4D-FAR is robust to noisy correspondences, it requires a minimal set of reliable motion cues and cannot recover dense deformations if the upstream matcher fails across the sequence. Jointly training the matcher and field predictor could mitigate this, but backpropagating through 3D matchers over long sequences incurs high memory overhead and sacrifices modularity. Additionally, the PCA canonical frame is sensitive to symmetric geometries, where near-identical eigenvalues cause ambiguous frame orientations. Future work includes memory-efficient end-to-end training and canonical frame constructions that remain stable on symmetric shapes.

\section{Conclusion}

We presented 4D-FAR, a feed-forward framework for 4D non-rigid point cloud registration from sparse correspondences. By combining HKS-guided soft partitioning, space-time attention refinement, and frame averaging, our method directly satisfies the key requirements of practical dynamic registration: high accuracy, robustness to noise and partial occlusions, computational efficiency, and $SE(3)$-equivariance. Furthermore, its extractor-agnostic design lets us integrate arbitrary off-the-shelf matchers, providing a versatile solution for dynamic 3D vision.

\section*{LLM Usage Statement}
During the preparation of this work, the authors used OpenAI's ChatGPT and Google's Gemini at an assistive level to improve the readability and language of the manuscript, as well as edit and refine implementation code and experiment execution scripts. No LLMs were used for ideation, literature search, data generation, or figures. The authors verified and edited all outputs and take full responsibility for the content of this submission.

{
    \small
    \bibliographystyle{ieeenat_fullname}
    \bibliography{main}
}

\clearpage
\appendix
\setcounter{page}{1}
\maketitlesupplementary

\section{Network Architectures and Hyperparameters}
\label{sec:supp_architecture}

This section details the architecture and hyperparameters of 4D-FAR used across all main experiments ($S=256$, $D=128$, $L=6$, $H=8$, $M=10$). Unless stated otherwise, all MLPs use GELU activations between hidden layers and no activation after the final linear layer. \autoref{tab:supp_layers} summarizes all network modules, which total $1.10$M trainable parameters.

\paragraph{HKS-Guided Soft Partitioning.}
Since the source $\mathcal{X}_0$ is a raw point cloud without mesh connectivity, we approximate its discrete Laplace-Beltrami operator on a $k$-nearest-neighbor graph ($k=30$). We weight the graph edges with a Gaussian kernel whose bandwidth equals the mean distance to the $30$-th nearest neighbor, and apply density normalization~\cite{coifman2006diffusion} to account for non-uniform point sampling. From the resulting normalized graph Laplacian, we extract the $128$ leading non-trivial eigenpairs and compute the multi-scale HKS at $16$ logarithmically spaced diffusion times in $[4, 250]$ to obtain the per-point complexity weights $w(\mathbf{x}_i)$. For the soft membership fields, the learnable temperature parameter is initialized to $\log\tau = 6.48$ ($\tau \approx 650$).

\paragraph{Local Deformation State Encoding ($\Psi_{\mathrm{feat}}$ and $\Psi_{\mathrm{mom}}$).}
The correspondence embedding network $\Psi_{\mathrm{feat}}$ is a 3-layer MLP ($7 \rightarrow 128 \rightarrow 128 \rightarrow 128$) that lifts each 7D correspondence descriptor into $\mathbb{R}^{128}$. During spatial moment pooling, we set the numerical stability constant of the partition mass $m_{t,s}$ to $\epsilon = 10^{-6}$. The network $\Psi_{\mathrm{mom}}$ is a 2-layer MLP ($388 \rightarrow 128 \rightarrow 128$) that takes the concatenated vector $[\operatorname{vec}(\boldsymbol{\mu}_{t,s}^{(1)});\, \mathbf{c}_s;\, w_s] \in \mathbb{R}^{3D+4}$ as input.

\paragraph{Space-Time Token Refinement.}
Each of the $L=6$ factorized space-time attention blocks consists of an intra-frame spatial attention layer $\operatorname{MHSA}_{\mathrm{sp}}^{(\ell)}$ followed by a causal temporal attention layer $\operatorname{MHSA}_{\mathrm{tmp},M}^{(\ell)}$. Both layers follow the standard multi-head self-attention design~\cite{vaswani2017attention} with $H=8$ heads of dimension $16$, scaled dot-product softmax attention, a linear output projection ($128 \rightarrow 128$), and a residual connection with Layer Normalization ($\operatorname{LN}$). While $\operatorname{MHSA}_{\mathrm{sp}}$ attends globally across all $S=256$ region tokens within frame $t$, $\operatorname{MHSA}_{\mathrm{tmp},M}$ applies a causal mask restricting attention to the preceding $M=10$ frames $\{\max(1,t-M+1),\dots,t\}$. We omit spatial positional encodings since partition location and scale are already injected via $\mathbf{c}_s$ and $w_s$ in $\Psi_{\mathrm{mom}}$, and use standard sinusoidal positional encodings~\cite{vaswani2017attention} for the temporal embedding $\mathbf{e}_t^{\mathrm{time}}$.

\paragraph{Dense Field Decoding ($\Psi_{\mathrm{slope}}$ and $\mathcal{D}_\theta$).}
The slope head $\Psi_{\mathrm{slope}}$ is a 2-layer MLP ($128 \rightarrow 128 \rightarrow 384$) whose output is reshaped into the local spatial gradient matrix $\mathbf{G}_{t,s} \in \mathbb{R}^{3 \times 128}$. The displacement decoder $\mathcal{D}_\theta$ is a residual MLP mapping the blended latent feature $\mathbf{z}(\mathbf{x}, t) \in \mathbb{R}^{128}$ to the 3D displacement $\mathbf{u}(\mathbf{x}, t) \in \mathbb{R}^3$. It comprises an input linear layer ($128 \rightarrow 256$), one residual block ($256 \rightarrow 256$) with GELU activation, an intermediate linear-GELU layer ($256 \rightarrow 128$), and a final linear projection ($128 \rightarrow 3$).

\paragraph{Frame Averaging and Training Objective.}
To construct the canonical frame set $\mathcal{F}(\mathcal{X}_0)$, we compute the eigenvectors of the centered source covariance matrix, sort them by decreasing eigenvalue, and ensure a right-handed coordinate system ($\det = +1$). Applying the four proper sign permutations $(+,+,+)$, $(+,-,-)$, $(-,+,-)$, and $(-,-,+)$ to the principal axes yields the four canonical rotations $\{\mathbf{R}_m\}_{m=1}^4$. HKS weights, partition assignments, and match confidences are $SE(3)$-invariant and shared across all four frames. For the trajectory reconstruction loss, we set $\lambda_{\mathrm{c}} = 0.1$ and $\epsilon_{\mathrm{c}} = 10^{-4}$.

\begin{table}[!t]
\centering
\footnotesize
\setlength{\tabcolsep}{3.5pt}
\resizebox{\columnwidth}{!}{%
\begin{tabular}{l l r}
\toprule
Module & Architecture / Dimensions ($\text{in} \rightarrow \text{out}$) & Params \\
\midrule
Soft membership & Learnable temperature $\log\tau$ & 1 \\
$\Psi_{\mathrm{feat}}$ & MLP: $7 \rightarrow 128 \rightarrow 128 \rightarrow 128$ & 34.4K \\
$\Psi_{\mathrm{mom}}$ & MLP: $388 \rightarrow 128 \rightarrow 128$ & 66.3K \\
Space-time ($\times 6$) & $\operatorname{MHSA}_{\mathrm{sp}} + \operatorname{LN}$, $\operatorname{MHSA}_{\mathrm{tmp},M} + \operatorname{LN}$ & 795.6K \\
\quad $\hookrightarrow$ per MHSA & QKV: $128 \rightarrow 384$, Out: $128 \rightarrow 128$ ($H=8$) & --- \\
Token $\operatorname{LN}$s & $2 \times \operatorname{LN}(128)$ (input \& output skip) & 0.5K \\
$\Psi_{\mathrm{slope}}$ & MLP: $128 \rightarrow 128 \rightarrow 384$ & 66.0K \\
$\mathcal{D}_\theta$ & $128 \rightarrow 256$, Res($256 \rightarrow 256$), $256 \rightarrow 128 \rightarrow 3$ & 132.5K \\
\midrule
\textbf{Total} & & \textbf{1.10M} \\
\bottomrule
\end{tabular}%
}
\caption{\textbf{Layer-wise architecture of 4D-FAR} ($S=256$, $D=128$). All hidden MLP layers use GELU activations.}
\label{tab:supp_layers}
\end{table}

\section{Correspondence Quality}
\label{sec:corr_quality}
Correspondence quality is measured using the inlier ratio (IR) and non-rigid feature matching recall (NFMR), following the settings of Lepard~\cite{li2022lepard}. \autoref{tab:corr_extraction} reports the performance of correspondence extraction of GeoTransformer and Lepard. Both extractors deteriorate as noise increases and with occlusion. These settings expose the deformation estimators to different levels of correspondence reliability.

\begin{table}[!htbp]
\centering
\caption{Correspondence extraction results across different noise levels ($\sigma$) and occlusion.}
\label{tab:corr_extraction}
\footnotesize
\setlength{\tabcolsep}{3pt}
\resizebox{\columnwidth}{!}{%
\begin{tabular}{l cc cc cc}
\toprule
& \multicolumn{2}{c}{\textbf{DT4D-A}} & \multicolumn{2}{c}{\textbf{DT4D-H}} & \multicolumn{2}{c}{\textbf{CAPE$^\dagger$}} \\
\cmidrule(lr){2-3} \cmidrule(lr){4-5} \cmidrule(lr){6-7}
\textbf{Method} & NFMR$_{\uparrow}$ & IR$_{\uparrow}$ & NFMR$_{\uparrow}$ & IR$_{\uparrow}$ & NFMR$_{\uparrow}$ & IR$_{\uparrow}$ \\
\midrule
\multicolumn{7}{l}{\textit{Clean ($\sigma=0$)}} \\
GeoTransformer & 87.33 & 94.13 & 79.31 & 87.73 & 56.72 & 61.20 \\ 
Lepard         & 98.25 & 98.68 & 85.82 & 90.12 & 40.77 & 46.95 \\
\midrule
\multicolumn{7}{l}{\textit{Gaussian Noise ($\sigma=0.01$)}} \\
GeoTransformer & 65.86 & 90.84 & 54.66 & 86.66 & \multicolumn{2}{c}{--} \\ 
Lepard         & 89.82 & 91.83 & 66.32 & 74.86 & \multicolumn{2}{c}{--} \\
\midrule
\multicolumn{7}{l}{\textit{Gaussian Noise ($\sigma=0.03$)}} \\
GeoTransformer & 32.86 & 53.30 & 23.05 & 36.05 & \multicolumn{2}{c}{--} \\ 
Lepard         & 74.56 & 75.72 & 53.93 & 60.63 & \multicolumn{2}{c}{--} \\
\midrule
\multicolumn{7}{l}{\textit{Occlusion ($50\%$)}} \\
GeoTransformer & 64.53 & 92.25 & 57.24 & 84.86 & \multicolumn{2}{c}{--} \\ 
Lepard         & 73.25 & 97.63 & 62.94 & 88.65 & \multicolumn{2}{c}{--} \\
\bottomrule
\multicolumn{7}{l}{\scriptsize $^\dagger$Evaluated in a zero-shot generalization setting.}
\end{tabular}%
}
\end{table}

\section{Robustness to Correspondence Sparsity}
\label{sec:sparsity_robustness}

\begin{figure}[htbp]
  \centering
  \includegraphics[width=0.7\linewidth]{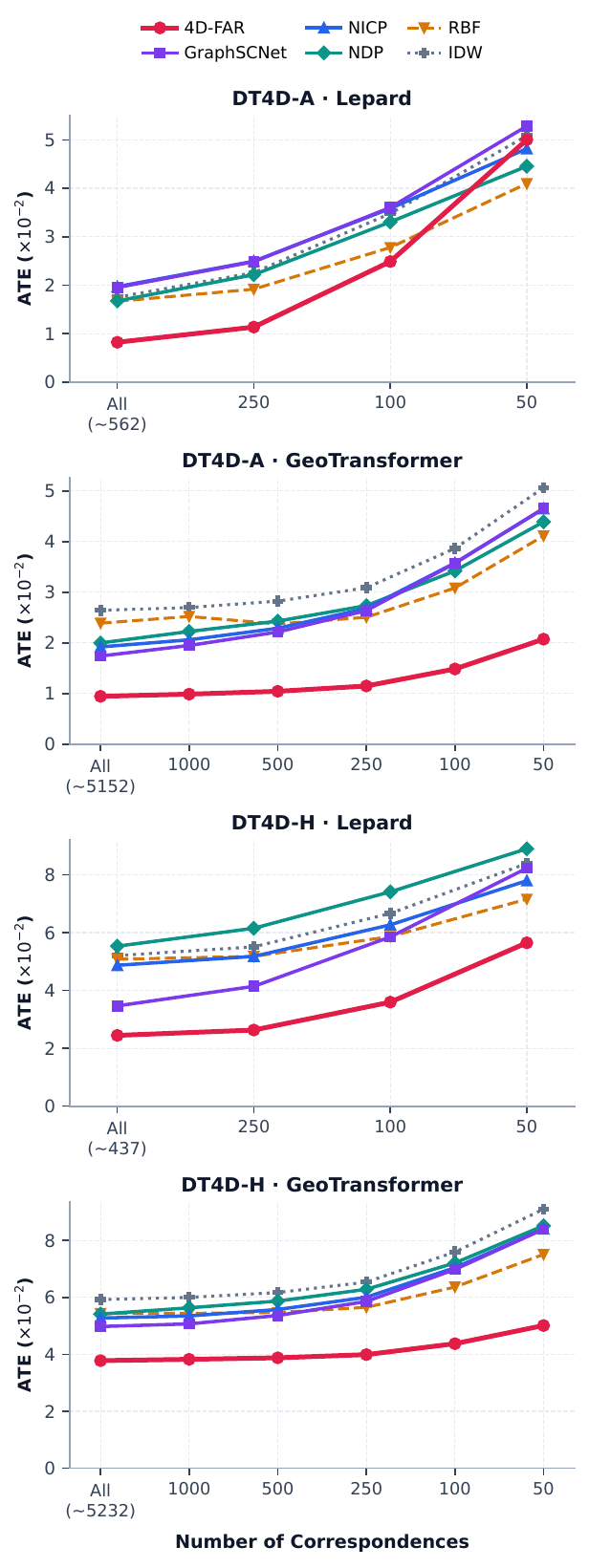}
    \caption{ATE ($\times 10^{-2}$, $\downarrow$) as a function of the number of correspondences on clean DT4D-A (top two) and DT4D-H (bottom two) using Lepard and GeoTransformer. 4D-FAR maintains the lowest error across nearly all correspondence budgets.}
  \label{fig:corr_sparsity}
\end{figure}

To evaluate robustness to correspondence sparsity, we vary the number of input matches on the clean DT4D-A and DT4D-H test splits using both Lepard \cite{li2022lepard} and GeoTransformer \cite{qin2023geotransformer}. Starting from all extracted matches per frame (on average $\sim 562$ and $\sim 437$ for Lepard, and $\sim 5{,}152$ and $\sim 5{,}232$ for GeoTransformer on DT4D-A and DT4D-H, respectively), we randomly subsample correspondences down to 50 matches per frame and evaluate all correspondence-based methods without retraining. \autoref{fig:corr_sparsity} reports the resulting ATE. Across both datasets and extractors, 4D-FAR achieves the lowest ATE over nearly the entire sparsity range. With GeoTransformer, 4D-FAR remains largely stable from all matches down to 250 and maintains a clear margin over all baselines even at 50 matches. With Lepard, 4D-FAR similarly outperforms all baselines down to 50 matches on DT4D-H and down to 100 matches on DT4D-A. Only in the most extreme setting of 50 Lepard matches on DT4D-A, where most of the $S = 256$ partitions receive no direct correspondences, 4D-FAR degrades more sharply.

\end{document}